\documentclass{article}

\usepackage{arxiv}

\usepackage[utf8]{inputenc}
\usepackage[T1]{fontenc}
\usepackage{hyperref}
\usepackage{url}
\usepackage{booktabs}
\usepackage{amsmath,amssymb,amsfonts}
\usepackage{nicefrac}
\usepackage{microtype}
\usepackage{enumitem}
\usepackage{graphicx}
\usepackage{natbib}
\usepackage{doi}
\usepackage{xcolor}
\usepackage{multirow}
\usepackage{siunitx}
\usepackage{subcaption}
\usepackage{tikz}
\usetikzlibrary{arrows.meta,positioning,fit,calc}
\usepackage[most]{tcolorbox}
\usepackage[capitalise,noabbrev]{cleveref}

\newtcolorbox{takeaway}{
  colback=gray!6, colframe=gray!45, boxrule=0.4pt, arc=1pt,
  left=4pt, right=4pt, top=2pt, bottom=2pt, fontupper=\small
}

\newcommand{\R}{\mathbb{R}}

\newcommand{\Sph}[1]{\mathcal{S}^{#1}}
\newcommand{\sg}{\operatorname{sg}}
\newcommand{\CE}{\operatorname{CE}}
\newcommand{\softmax}{\operatorname{softmax}}
\newcommand{\Lloc}{\mathcal{L}}
\newcommand{\Linfo}{\mathcal{L}_{\mathrm{InfoNCE}}}
\newcommand{\MP}{\mathrm{MP}}
\newcommand{\SG}{\mathrm{SG}}
\newcommand{\Dir}{\operatorname{Dir}}
\newcommand{\norm}[1]{\left\lVert #1 \right\rVert}

\newcommand{\coderepo}{\url{https://github.com/FedericoRubbi/locality-and-redundancy}}

\newcommand{\itmf}{\textbf{IT-MF}}
\newcommand{\infovit}{\textbf{InfoViT}}
\newcommand{\dcsm}{\textbf{DCSM}}
\newcommand{\grim}{\textbf{GRIM}}
\newcommand{\srr}{\textbf{SRR}}
\newcommand{\fedsym}{\textbf{FedSym}}
\newcommand{\wasym}{W-Asym}

\title{Locality and Redundancy:\\Attempts at Learning Without End-to-End Back-Propagation}

\author{
  Federico Rubbi, Nicola Garau, Nicola Conci, Kasim Sinan Yildirim, Giovanni Iacca\\
  University of Trento, Italy
}

\renewcommand{\shorttitle}{Locality and Redundancy}

\hypersetup{
  pdftitle={Locality and Redundancy: Attempts at Learning Without End-to-End Back-Propagation},
  pdfauthor={Federico Rubbi},
  pdfkeywords={local learning, forward-only learning, self-supervised learning, InfoNCE, parameter symmetry, federated learning, negative results},
}

\begin{document}
\maketitle

\begin{abstract}
Training neural networks without end-to-end back-propagation, using layer- or block-local objectives, can reduce memory and suit on-device and federated training. We report five lines of work toward this goal. Together, they suggest that local training has not yet converged on a recipe that matches back-propagation at scale. \footnote{Code and experimental results: \coderepo.} (1) An information-preserving local objective for MLPs lets each block improve on the previous one. It matches a back-propagation baseline of the same size on MNIST and Fashion-MNIST and outperforms it on CIFAR-10 and CIFAR-100, partly because the baseline lacks normalisation, but this was shown only for small MLPs. (2) Greedily trained vision transformers saturate after three or four blocks: the best local variant reaches 37\% on ImageNet-100 versus 60\% for end-to-end training. (3) Iteratively refining a label embedding with a shared diffusion denoiser remains at chance accuracy on CIFAR-100, and a weight-shared recurrent self-supervised encoder gains nothing after its first step. (4) Parameter symmetries in contrastive MLPs explain most of the loss incurred when averaging independently initialised models, and a shared asymmetric prior removes it. (5) In federated learning, however, in both server-based and decentralised settings, symmetry matters only at the first merge, and the prior does not improve the final model. Two mechanisms recur: local objectives that are identical across depth produce redundant blocks, and symmetries matter only between models that have not yet been merged. We close with the methodological lessons and directions for future work, in the hope that these experiments help researchers in a field that still has ample room for progress.
\end{abstract}
%(Information-Theoretic Mono-Forward, \itmf{}) 


\section{Introduction}
\label{sec:intro}

Back-propagation (BP) trains a network end to end: the gradient of a single loss at the output is propagated backwards
through every layer. This requires storing the activations of the whole network until the backward pass, forbids
updating a layer before all later layers have been computed, and in distributed scenarios such as federated learning it ties every client to the full
model and its gradients. Training without end-to-end back-propagation, with objectives that each layer or block can
optimise on its own, would reduce activation memory, allow layers to be trained in parallel, and suit on-device and
federated training, where memory and communication are the binding constraints. The Forward-Forward algorithm
\citep{hinton2022forward} renewed interest in this goal, and the more recent Mono-Forward \citep{gong2025monoforward} showed that a
local cross-entropy per layer can match back-propagation on small Multi-Layer Perceptrons (MLPs). This paper describes the research we carried out starting from that observation.

The work proceeded in five lines, each motivated by the outcome of the previous one. We first
asked whether a local objective that also preserves information about the input can close the gap to
BP in MLPs (we call this approach \emph{Information-Theoretic Mono-Forward}, in short \itmf{}, see \Cref{sec:itmf}), and then whether this survives a Vision Transformer (ViT) on ImageNet-100 (we call this approach \emph{Scaling Local Supervision to Vision Transformers}, in short \infovit{}, see \Cref{sec:vit}). When
greedily trained blocks saturated, we tried to replace a stack of different blocks with one shared module applied
repeatedly, first by refining a label embedding with a diffusion model (we call this approach \emph{Classification as Diffusion of Label Embeddings}, in short \dcsm{}, see \Cref{sec:dcsm}), then by refining the
representation itself with a recurrent encoder trained one step at a time (\grim{}) and with its convolutional
variant, the spatial recurrent ResNet (\srr{}). The rotational symmetry of
the contrastive objectives used in these models led to the last question: whether the parameter symmetries of
contrastive networks hurt when separately trained models are averaged, as in federated learning, and whether
breaking them helps (we call this approach \emph{Symmetry Breaking for Federated Contrastive Learning}, in short \fedsym{}, see \Cref{sec:fedsym}).

Every line produced a negative or mixed result at our budgets. Two mechanisms explain most of them. The first one is
\emph{redundancy}: when every block or step of a network receives the same local objective, later blocks have
nothing left to learn, and depth yields no improvement after the first few blocks (greedy vision transformers and \grim{}). The one line whose local task
changed with depth, \itmf{} with its decreasing label noise, is also the one in which accuracy kept rising with depth,
although only in MLPs. The second mechanism is that \emph{parameter symmetries matter only at the first merge}: they are large
when independently initialised models are averaged once, and a shared asymmetric prior removes most of the merge penalty, but a
single synchronisation repairs the damage, after which symmetric and asymmetric models train equally well (\fedsym{}).

\paragraph{Contributions.}
This paper makes no claim of a new method. Its contribution is a record of five exploratory experiments, in
which each line's method and results are given together, including the experiments that failed. For the greedy and
recurrent models, the per-block and per-step probes, and the near-parallel gradients of consecutive recurrent steps,
are consistent with redundancy as one explanation of the saturation. For
contrastive MLPs in federated learning, the results suggest that parameter symmetries matter little beyond the first
merge, in the settings we tried: small MLPs, FedAvg and serverless gossip. We also describe the
methodological lessons that follow from the experiments, and we list directions for future work.

\paragraph{Outline.}
\Cref{sec:related} places the work in the literature, and \cref{sec:settings} describes the common experimental settings.
\Cref{sec:experiments} reports the five investigated lines of research, each with its motivation, method, setup, results, and analysis.
\Cref{sec:lessons} gathers the lessons and future directions, and \cref{sec:conclusion} concludes.
\section{Related Work}
\label{sec:related}

\Cref{tab:related} summarises the main lines of related work by category and notes how each connects to the experiments reported in this paper. The representative methods are described in the following.

\begin{table}[t]
  \centering
  \caption{Summary of related state-of-the-art methods grouped by category, their core mechanisms, and their role in this paper.}
  \label{tab:related}
  \footnotesize
  \begin{tabular}{@{}
    >{\raggedright\arraybackslash}p{1.30in}
    >{\raggedright\arraybackslash}p{2.22in}
    >{\raggedright\arraybackslash}p{1.43in}
    >{\raggedright\arraybackslash}p{1.05in}
  @{}}
    \toprule
    Category & Representative methods & Core mechanism & Role in this paper \\
    \midrule
    \multicolumn{4}{@{}l}{\textit{Local and forward-only learning}} \\
    \addlinespace[1.5pt]
    \hspace{0.5em}Feedback alignment & FA~\citep{lillicrap2016random}, DFA~\citep{nokland2016direct} & Fixed random feedback matrices replace transposed-weight BP & Baselines (\cref{sec:itmf}) \\
    \addlinespace[2.5pt]
    \hspace{0.5em}Local / greedy & Local errors~\citep{nokland2019training}, Greedy / DGL~\citep{belilovsky2019greedy,belilovsky2020decoupled}, GIM~\citep{lowe2019putting}, LoCo~\citep{xiong2020loco}, InfoPro~\citep{wang2021revisiting} & Layer- or block-local supervised or contrastive losses; input preservation & \itmf{}, \infovit{} (\cref{sec:itmf,sec:vit}) \\
    \addlinespace[2.5pt]
    \hspace{0.5em}Forward-only & Forward-Forward~\citep{hinton2022forward}, Mono-Forward~\citep{gong2025monoforward} & Forward-only local goodness or class-projection losses & Starting point for \itmf{} (\cref{sec:itmf}) \\
    \midrule
    \multicolumn{4}{@{}l}{\textit{Contrastive learning and its symmetries}} \\
    \addlinespace[1.5pt]
    \hspace{0.5em}Contrastive losses & InfoNCE~\citep{oord2018representation}, SimCLR~\citep{chen2020simple}, SupCon~\citep{khosla2020supervised} & Rotation-invariant inner-product losses on $\Sph{d-1}$ & Losses in \dcsm{}, \grim{}, \fedsym{} \\
    \addlinespace[2.5pt]
    \hspace{0.5em}Ordering \& remedies & Nested Dropout~\citep{rippel2014learning}, Matryoshka~\citep{kusupati2022matryoshka}, BYOL~\citep{grill2020bootstrap}, PCGrad~\citep{yu2020gradient} & Ordered coordinates; momentum targets and gradient surgery & Ablations in \grim{}, \srr{} (\cref{sec:grim}) \\
    \midrule
    \textit{Transformers} & Transformer~\citep{vaswani2017attention}, ViT~\citep{dosovitskiy2021image}, DeiT~\citep{touvron2021training} & Uniform stack of self-attention and MLP blocks with residual paths & Block-wise testbed in \infovit{} (\cref{sec:vit}) \\
    \midrule
    \textit{Diffusion for classification} & DDPM / DDIM~\citep{ho2020denoising,song2021denoising}, CARD~\citep{han2022card}, Hyperspherical Prototypes~\citep{mettes2019hyperspherical} & Iterative denoising conditioned on input; class prototypes on $\Sph{d-1}$ & Label-embedding diffusion in \dcsm{} (\cref{sec:dcsm}) \\
    \midrule
    \textit{Recurrent depth} & Universal Transformer~\citep{dehghani2019universal}, DEQ~\citep{bai2019deep}, recurrent extrapolation~\citep{schwarzschild2021can} & Weight-tied module applied iteratively, trained end to end & Step-wise greedy test in \grim{} (\cref{sec:grim}) \\
    \midrule
    \multicolumn{4}{@{}l}{\textit{Parameter symmetries, model merging and federated learning}} \\
    \addlinespace[1.5pt]
    \hspace{0.5em}Federated optimisation & FedAvg~\citep{mcmahan2017communication}, FedProx~\citep{li2020federated}, SCAFFOLD~\citep{karimireddy2020scaffold}, federated SSL~\citep{zhang2020federated} & Client weight averaging and drift correction & Federated setup of \fedsym{} (\cref{sec:fedsym}) \\
    \addlinespace[2.5pt]
    \hspace{0.5em}Post-hoc alignment & Git Re-Basin~\citep{ainsworth2023git}, FedMA~\citep{wang2020federated}, DIMAT~\citep{saadati2024dimat}, single global merge~\citep{zhu2026single} & Permuting neurons before averaging to restore mode connectivity & Alignment oracle ($\SG$) in \fedsym{} (\cref{sec:fedsym}) \\
    \addlinespace[2.5pt]
    \hspace{0.5em}Symmetry breaking & \wasym{}~\citep{lim2024empirical}, TNA-PFN~\citep{li2024training} & Freezing partial weights during training to remove permutation symmetry & Shared asymmetric prior in \fedsym{} (\cref{sec:fedsym}) \\
    \bottomrule
  \end{tabular}
\end{table}

\paragraph{Local and forward-only learning.}
Alternatives to back-propagation either replace the backward pass or remove the need for one. Feedback alignment
\citep{lillicrap2016random} and direct feedback alignment \citep{nokland2016direct} send the error through fixed random
matrices instead of the transposed weights. Local learning instead gives every layer or block its own objective:
local classifiers and similarity matching \citep{nokland2019training}, greedy layer-wise training that scales to
ImageNet \citep{belilovsky2019greedy} and its decoupled, parallel variant \citep{belilovsky2020decoupled}, and
gradient-isolated contrastive modules \citep{lowe2019putting,xiong2020loco}. The Forward-Forward algorithm
\citep{hinton2022forward} trains each layer to separate positive from negative data with a single forward pass, and
later work showed that its layers collaborate poorly \citep{lorberbom2024layer}. Mono-Forward
\citep{gong2025monoforward}, the starting point of our first line, trains each layer with a local cross-entropy over
learned class projections and reports accuracy close to back-propagation on MLPs. Two analyses are closest to our
diagnosis: \citet{wang2021revisiting} show that greedy local supervision discards task-relevant information in early
layers and propose to preserve information about the input, as \itmf{} does (\Cref{sec:itmf}); and \citet{sakamoto2024endtoend} contrast
the information-bottleneck behaviour \citep{tishby2000information} of end-to-end and layer-wise training, finding that
end-to-end training differentiates the roles of layers while layer-wise training does not.

\paragraph{Contrastive learning and its symmetries.}
InfoNCE \citep{oord2018representation}, in the form used by SimCLR \citep{chen2020simple}, is the objective of our
self-supervised experiments: it trains the adapter and every recurrent step of \grim{} and the client encoders of
\fedsym{}. Its behaviour is characterised by the alignment and uniformity of the embeddings on the sphere
\citep{wang2020understanding}, and SupCon \citep{khosla2020supervised}, its extension to labelled data, is one of the
training objectives of the \dcsm{} denoiser. Because the loss depends only on inner products, it is invariant to
rotations of the embedding. This invariance motivated the representation dimensional encoding of \grim{} and, together
with the permutation symmetry of hidden units, the asymmetric priors of \fedsym{}. Nested dropout
\citep{rippel2014learning} and Matryoshka representations \citep{kusupati2022matryoshka} impose an order on the
coordinates by training prefixes of the embedding. We compare both with the representation dimensional encoding in the
symmetry-breaking ablation of \grim{} (\cref{tab:grim_ablation}). Momentum targets \citep{grill2020bootstrap} and
gradient surgery for conflicting objectives \citep{yu2020gradient} are the remedies tried against interference
between the recurrent steps of \srr{} (\cref{tab:grim_srr}).

\paragraph{Transformers.}
The Transformer \citep{vaswani2017attention} stacks identical blocks of self-attention and MLP layers with residual
connections, and the Vision Transformer (ViT) \citep{dosovitskiy2021image} applies it to a sequence of image patches,
classifying from an additional CLS token. DeiT \citep{touvron2021training} showed that it can be trained on ImageNet
alone with strong data augmentation and regularisation. Because every block has the same input and output shape, a
ViT can be cut into blocks that each carry their own classifier, which makes it a natural test of block-wise
training. \infovit{} (\cref{sec:vit}) is our attempt in this direction: it trains a ViT greedily, block by block, as
\citet{belilovsky2019greedy} do for convolutional networks, and adds to every block the input-reconstruction term of
\itmf{}, in the spirit of the information-preserving local losses of \citet{wang2021revisiting}.

\paragraph{Diffusion for classification.}
Denoising diffusion models \citep{ho2020denoising} and their deterministic samplers \citep{song2021denoising} refine a
sample through a sequence of related tasks performed by one network. CARD \citep{han2022card} applies diffusion to
classification and regression by denoising the label conditioned on the input, and hyperspherical prototype networks
\citep{mettes2019hyperspherical} place class embeddings on the sphere, as \dcsm{} does (\Cref{sec:dcsm}).

\paragraph{Recurrent depth.}
Weight-tied models apply one module repeatedly: the Universal Transformer \citep{dehghani2019universal}, deep
equilibrium models that solve for the fixed point of a layer \citep{bai2019deep}, and recurrent networks that
extrapolate to harder problems by thinking for more steps \citep{schwarzschild2021can}. All of them are trained end to
end; \grim{} (\Cref{sec:grim}) asks whether such a model can instead be trained one step at a time.

\paragraph{Parameter symmetries, model merging and federated learning.}
FedAvg \citep{mcmahan2017communication} averages client models, and Dirichlet label skew \citep{hsu2019measuring} is
the standard model of heterogeneous clients; FedProx \citep{li2020federated} and SCAFFOLD \citep{karimireddy2020scaffold}
correct client drift. Averaging is only meaningful if the models lie in a connected low-loss region
\citep{frankle2020linear}; permutations of hidden units break this, and aligning them restores linear mode
connectivity \citep{entezari2022role,ainsworth2023git}. FedMA \citep{wang2020federated} aligns neurons before averaging,
and DIMAT \citep{saadati2024dimat} merges aligned models in decentralised training, where a single global merge can
be surprisingly effective \citep{zhu2026single}. Instead of aligning, one can remove the symmetry: W-Asymmetric
networks \citep{lim2024empirical} fix part of each weight row to break permutation symmetry and obtain linear mode
connectivity without alignment, and TNA-PFN \citep{li2024training} fixes part of the weights during training to
improve model fusion, including in federated learning; it is the closest prior work to \fedsym{} (\Cref{sec:fedsym}). Federated
contrastive learning itself was studied by \citet{zhang2020federated}.

\section{Notation and Experimental Settings}
\label{sec:settings}

\paragraph{Notation.}
\Cref{tab:notation} collects the symbols used throughout the paper. The local loss $\Lloc$ is always the loss that
a block, step, or client model is trained or evaluated with; its exact form is given where it is introduced.

\begin{table}[ht!]
  \centering
  \caption{Notation used in the paper.}
  \label{tab:notation}
  \small
  \begin{tabular}{@{}lll@{}}
    \toprule
    Symbol & Meaning & Introduced in \\
    \midrule
    $\Lloc$, $\Lloc^{(i)}$ & local loss (of block or step $i$); InfoNCE test loss of a model in \fedsym{} & \cref{eq:itmf,eq:mp} \\
    $\Linfo$, $\tau$ & InfoNCE loss and its temperature & \cref{sec:grim} \\
    $\sg(\cdot)$ & stop-gradient: identity forward, zero gradient & \cref{eq:itmf} \\
    $L$, $T$ & number of blocks; number of recurrent steps & \cref{sec:itmf,sec:grim} \\
    $h_i$, $h_t$ & representation after block $i$ or step $t$ & \cref{eq:itmf,eq:grim} \\
    $y^\ast$, $\tilde{y}^{(i)}$, $\alpha_i$ & one-hot label; noisy target of block $i$; its concentration & \cref{eq:itmf} \\
    $\gamma$ & weight of the reconstruction term & \cref{eq:itmf} \\
    $e_t$, $\kappa$ & step embedding; learned log-concentrations of RDE & \cref{eq:grim,eq:rde} \\
    $Y_t$, $C$, $e(k)$ & noisy label embedding; image context; class embedding & \cref{eq:dcsm} \\
    $\Sph{d-1}$ & unit sphere in $\R^d$ & \cref{eq:dcsm} \\
    $\MP$, $\SG$ & merge penalty; symmetry gap (nats) & \cref{eq:mp} \\
    $E$, $\alpha$ & local epochs per round; Dirichlet concentration of the label skew & \cref{sec:fedsym} \\
    \bottomrule
  \end{tabular}
\end{table}

\paragraph{Datasets.}
The MLP-based lines of experiments consider MNIST \citep{lecun1998gradient}, Fashion-MNIST (F-MNIST in tables)
\citep{xiao2017fashion} and CIFAR-10/100
\citep{krizhevsky2009learning}, along with Tiny-ImageNet \citep{le2015tiny}, having 200 classes at $64 \times 64$ pixels; the larger-scale ViT experiments consider ImageNet-100 \citep{tian2020contrastive}, a 100-class subset of ImageNet at $224 \times 224$ pixels, and CIFAR-100. \Cref{tab:overview} lists which line of experiments uses which data. We always report accuracy on the official
test split; where hyper-parameters were selected on held-out data, the validation split is taken from the training
set.

\begin{table}[ht!]
  \centering
  \caption{The five lines of experiments reported in the paper.}
  \label{tab:overview}
  \small
  %\resizebox{\linewidth}{!}{%
  \begin{tabular}{@{}lll@{}}
    \toprule
    Experiment & Models & Data \\
    \midrule
    \itmf{} & MLP, 8 blocks & MNIST, F-MNIST, CIFAR-10/100 \\
    \infovit{} & ViT, 8 blocks & ImageNet-100, CIFAR-100 \\ %/ Greedy ViT 
    \dcsm{} & ViT encoder, ResMLP denoiser & CIFAR-100 \\
    \grim{} & MLP; recurrent encoder; recurrent ResNet & CIFAR-10, Tiny-ImageNet \\
    \fedsym{} & MLP (+ residual) & MNIST, F-MNIST, CIFAR-10 \\
    \bottomrule
  \end{tabular}
  %}
\end{table}

\paragraph{Evaluation.}
Supervised models are evaluated by top-1 test accuracy. Self-supervised encoders (\grim{}, \fedsym{}) are evaluated by
a linear probe, i.e., a linear classifier trained on frozen features, and in \fedsym{} also by a $k$-nearest-neighbour
classifier. Because every line of experiments asks whether depth helps, we also evaluate intermediate representations: the local head
of every block, or a linear probe trained at every block or recurrent step. For recurrent models we use, in addition,
an \emph{elastic probe}: a single head trained at the last step and applied at earlier steps, which measures whether
the model could stop early without a separate classifier per step.

\paragraph{Diagnostics.}
%were introduced along the way and 
Three diagnostics are used throughout the paper, namely:
\begin{itemize}[leftmargin=*]
    \item The cosine between the gradients that the losses of two steps induce on shared weights, and the fraction of step pairs whose gradients conflict (negative cosine), which measure whether different steps ask for different changes (\cref{sec:grim}). 
    \item The merge penalty and the symmetry gap, which measure how much is lost by averaging independently trained models and how much of that loss is due to parameter symmetries (\cref{eq:mp}).
    \item A cross-model distance between the normalised coordinates of two independently trained encoders, which measures whether a symmetry-breaking regime makes coordinates identifiable (\cref{tab:grim_ablation}).
\end{itemize}

\section{Experiments}
\label{sec:experiments}
We report below the five different attempts made and the main experimental results.

\subsection{Information-Theoretic Mono-Forward (\itmf{})}
\label{sec:itmf}

\paragraph{Motivation and hypothesis.}
Mono-Forward (MF) \citep{gong2025monoforward} trains each layer of an MLP with a local cross-entropy: a projection
matrix maps the layer's activations to class scores, and the layer receives no gradient from above. MF is
competitive with BP on small MLPs, but a purely supervised local objective pushes every layer, from
the first one on, to keep only what is predictive of the label \citep{tishby2000information}; information that a later
layer could have used is discarded before it gets there. \itmf{} changes the local objective in two ways: each block
also reconstructs its own input, so that it preserves information about it, and early blocks are trained on noisy
targets, so that they commit to the label only gradually. Our hypothesis was that, with this objective, later blocks
keep improving on earlier ones and the network closes the gap to back-propagation.

\begin{figure}[ht!]
  \centering
  \includegraphics[width=\linewidth]{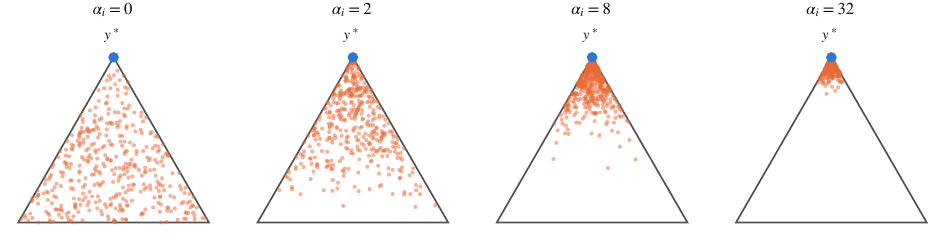}
  \caption{Noisy targets $\tilde{y}^{(i)} \sim \Dir(\alpha_i y^\ast + \mathbf{1})$ for three classes, drawn on the
  probability simplex; each point is one sampled target and the top corner is the one-hot label $y^\ast$. For
  $\alpha_i = 0$ the target is uniform over the simplex and carries no information about the label; as $\alpha_i$
  grows, it concentrates on $y^\ast$. Early blocks of \itmf{} are trained with small $\alpha_i$ and the last block
  with the largest. The values of $\alpha_i$ are illustrative.}
  \label{fig:itmf_noise}
\end{figure}

\paragraph{Method.}
Each block $i$ has an encoder $W_e^{(i)}$, a local head $W_h^{(i)}$ and a decoder $W_d^{(i)}$, and is trained with
\begin{equation}
  \Lloc^{(i)} = \CE\big(\hat{y}^{(i)}, \tilde{y}^{(i)}\big) + \gamma \Big(1 - \cos\big(\hat{h}_{i-1}, \sg(h_{i-1})\big)\Big),
  \qquad \tilde{y}^{(i)} \sim \Dir\big(\alpha_i y^\ast + \mathbf{1}\big),
  \label{eq:itmf}
\end{equation}
where $\hat{y}^{(i)} = \softmax(W_h^{(i)} h_i)$, $\hat{h}_{i-1}$ is the decoder's reconstruction of the block input,
and $\alpha_i = \alpha_{\max}\, s\big(\tfrac{i-1}{L-1}\big)$ grows from $0$ (a uniformly random target) to
$\alpha_{\max}$ along an increasing schedule $s:[0,1]\to[0,1]$ (cosine, quadratic or exponential). The soft target
$\tilde{y}^{(i)}$ is resampled for every example; for large $\alpha_i$ it concentrates on the one-hot label $y^\ast$.
The input of each block is detached, so each loss trains only its own block, and the prediction of the network is
the head of the last block (\cref{fig:itmf_noise}).

\begin{figure}[ht!]
  \centering
  \includegraphics[width=\linewidth, trim=0 80pt 0 0, clip]{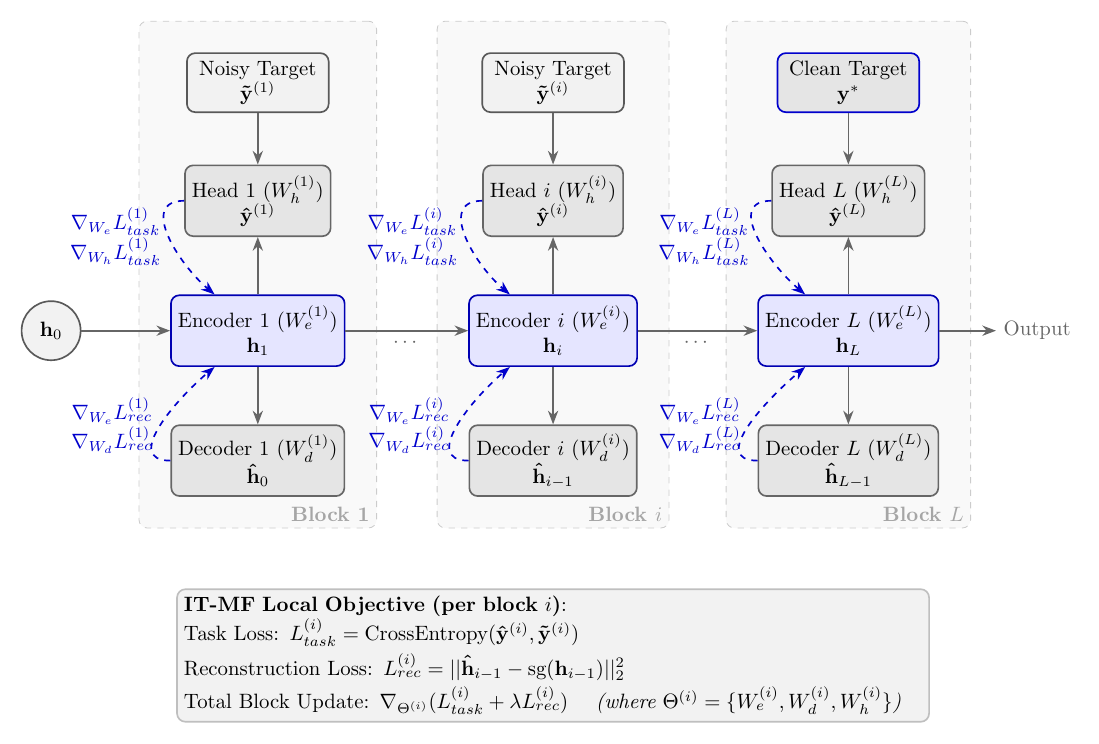}
  \caption{Architecture of \itmf{}. Each block has an encoder, a local head that predicts the (noisy) target and a
  decoder that reconstructs the block input. Dashed arrows are the gradients of the local losses; they do not leave
  the block, so no gradient flows between blocks. Block $i$ is trained on a noisy target $\tilde{\mathbf{y}}^{(i)}$
  and the last block on the clean one $\mathbf{y}^\ast$.}
  \label{fig:itmf_arch}
\end{figure}

\paragraph{Setup.}
A block consists of LayerNorm, a linear encoder, an activation, and dropout; the decoder is either tied to the encoder
($W_d = W_e^\top$) or free. We use 8 blocks of width 3072, a single Adam optimiser with cosine annealing over the sum
of the block losses, 25 epochs and no augmentation. The baseline is an MLP of the same size trained end-to-end with
back-propagation (ReLU, dropout, no normalisation), with linear probes on its intermediate layers that are trained on
detached features. We run an Optuna optimisation to find the best hyper-parameters of both methods
(\cref{app:hparams}), which brought little or no improvement.

\begin{figure}[!ht]
  \centering
  \includegraphics[width=\linewidth]{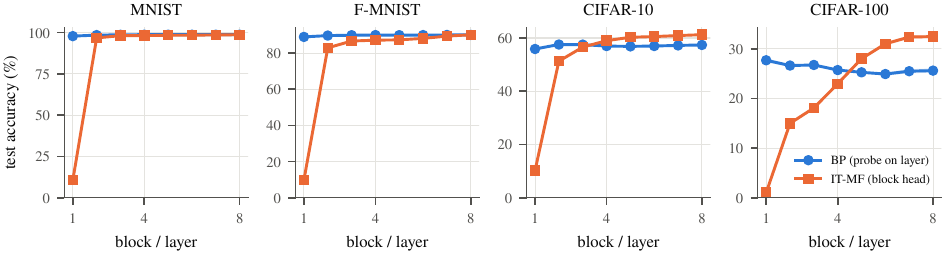}
  \caption{Test accuracy after every block of the rerun of \cref{tab:itmf_mlp} (mean, band $\pm$ std). \itmf{}: the block's own head; block~1 is trained on a uniformly random target
  ($\alpha_1 = 0$), so it is at chance by design. BP: a linear probe on each layer of the same-size network, trained
  on detached features, so it does not affect the network.}
  \label{fig:itmf_blocks}
\end{figure}

\paragraph{Results.}
As shown in \cref{tab:itmf_mlp}, \itmf{} and a back-propagation network of the same size are tied on MNIST and Fashion-MNIST (98.72\% against
98.71\%, and 89.92\% against 90.09\%). On CIFAR-10 and CIFAR-100, \itmf{} is ahead, 61.30\% against
57.39\% and 32.63\% against 25.61\%. Part of this difference is architectural: the back-propagation MLP
has no normalisation and gets worse with depth on CIFAR-100 (a probe after the first layer reaches 27.7\%, the full
network 25.6\%), while every \itmf{} block starts with LayerNorm. \Cref{fig:itmf_blocks} shows that the
hypothesis holds within the network: \itmf{} improves with almost every block, from 51.3\% after block 2 to 61.2\%
after block 8 on CIFAR-10 and from 15.0\% to 32.5\% on CIFAR-100, whereas the probes of the back-propagation network
are flat or decline after the first layers. For reference, the numbers reported by \citet{gong2025monoforward} for
smaller networks are in the top half of \cref{tab:itmf_mlp}; they were obtained under a different setting and are
not directly comparable with our results. Furthermore, a convolutional version of \itmf{} performed worse than the MLP in early
experiments, and deeper models gave only small gains.

% Generated by scripts/collect_itmf_rerun.py from data/itmf_rerun.csv; do not edit by hand.
\newcommand{\itmfRerunRows}{%
  BP, same size (this work) & $98.71 \pm 0.03$ & $\mathbf{90.09 \pm 0.19}$ & $57.39 \pm 0.26$ & $25.61 \pm 0.43$ \\
  \itmf{} (this work) & $\mathbf{98.72 \pm 0.05}$ & $89.92 \pm 0.14$ & $\mathbf{61.30 \pm 0.08}$ & $\mathbf{32.63 \pm 0.31}$ \\
}

\begin{table}[!ht]
  \centering
  \caption{Test accuracy (\%) of MLPs trained with different learning rules. Top: results quoted from
  \citet[Table~3, arXiv v1]{gong2025monoforward} (2$\times$1000 ReLU MLP on MNIST and F-MNIST, 3$\times$2000 on CIFAR;
  mean $\pm$ std). Bottom: our results, with the same setting for both rows (8 blocks or layers of width 3072, Adam with cosine
  annealing, 25 epochs, no augmentation; mean $\pm$ std). The best result of each block is in bold.}
  \label{tab:itmf_mlp}
  \small
  \begin{tabular}{@{}lcccc@{}}
    \toprule
    Algorithm & MNIST & F-MNIST & CIFAR-10 & CIFAR-100 \\
    \midrule
    BP            & $98.69 \pm 0.05$ & $90.27 \pm 0.19$ & $54.25 \pm 0.26$ & $27.64 \pm 0.28$ \\
    FA            & $92.71 \pm 0.05$ & $84.49 \pm 0.15$ & $51.70 \pm 0.35$ & $17.01 \pm 0.20$ \\
    DFA           & $98.32 \pm 0.08$ & $89.17 \pm 0.07$ & $53.86 \pm 0.35$ & $21.76 \pm 0.28$ \\
    FF            & $97.35 \pm 0.07$ & $87.88 \pm 0.13$ & $46.55 \pm 0.22$ & --- \\
    MF (FF pred.) & $\mathbf{98.74 \pm 0.01}$ & $\mathbf{90.52 \pm 0.02}$ & $\mathbf{56.99 \pm 0.17}$ & $\mathbf{29.05 \pm 0.13}$ \\
    MF (BP pred.) & $\mathbf{98.74 \pm 0.02}$ & $90.51 \pm 0.05$ & $56.40 \pm 0.20$ & $28.27 \pm 0.25$ \\
    \midrule
    \itmfRerunRows
    \bottomrule
  \end{tabular}
\end{table}

\paragraph{Analysis.}
Within an MLP, the two changes do what they were meant to do: blocks keep improving with depth instead of
saturating, and the local learner matches an equally tuned back-propagation network on the easy datasets. On CIFAR,
the advantage over back-propagation is partly architectural, since the baseline has no normalisation, and it was only
shown on small MLPs. The objective also brings four extra hyper-parameters (the noise scale and its schedule, the
reconstruction weight and weight tying), and the four selected configurations use two different schedules, three
different activations and reconstruction weights from 0.6 to 8.2, so the method depends on its tuning. The natural
next question was whether the improvement with depth survives a modern architecture on a harder dataset.

\begin{takeaway}
\textbf{Takeaway}: A local objective that reconstructs its input and delays commitment to the label lets every block of an MLP improve
on the previous one, but the advantage over back-propagation was only shown on small MLPs.
\end{takeaway}
\subsection{Scaling Local Supervision to Vision Transformers}
\label{sec:vit}

\paragraph{Motivation and hypothesis.}
If the behaviour of \itmf{} reflects a property of the objective rather than of small MLPs, it should survive a modern
architecture and a harder dataset. We therefore trained a vision transformer \citep{dosovitskiy2021image} block by
block on ImageNet-100 \citep{tian2020contrastive}, following the greedy layer-wise approach of
\citet{belilovsky2019greedy}. The hypothesis was that a ViT whose blocks are trained with local objectives, with or
without the reconstruction term of \itmf{}, approaches the same ViT trained end to end.

\paragraph{Method.}
In the greedy ViT, each of the $L = 8$ transformer blocks has its own linear classification head on the CLS token and
receives a detached copy of the previous block's output, so its cross-entropy loss trains only that block. \infovit{}
adds the reconstruction term of \cref{eq:itmf} with weight 1: a decoder with its own attention layer and an MLP tied
to the transpose of the block's MLP reconstructs the normalised block input token by token, and the loss is one minus
the cosine similarity. Its heads average over all tokens instead of reading the CLS token, and it uses no label noise.

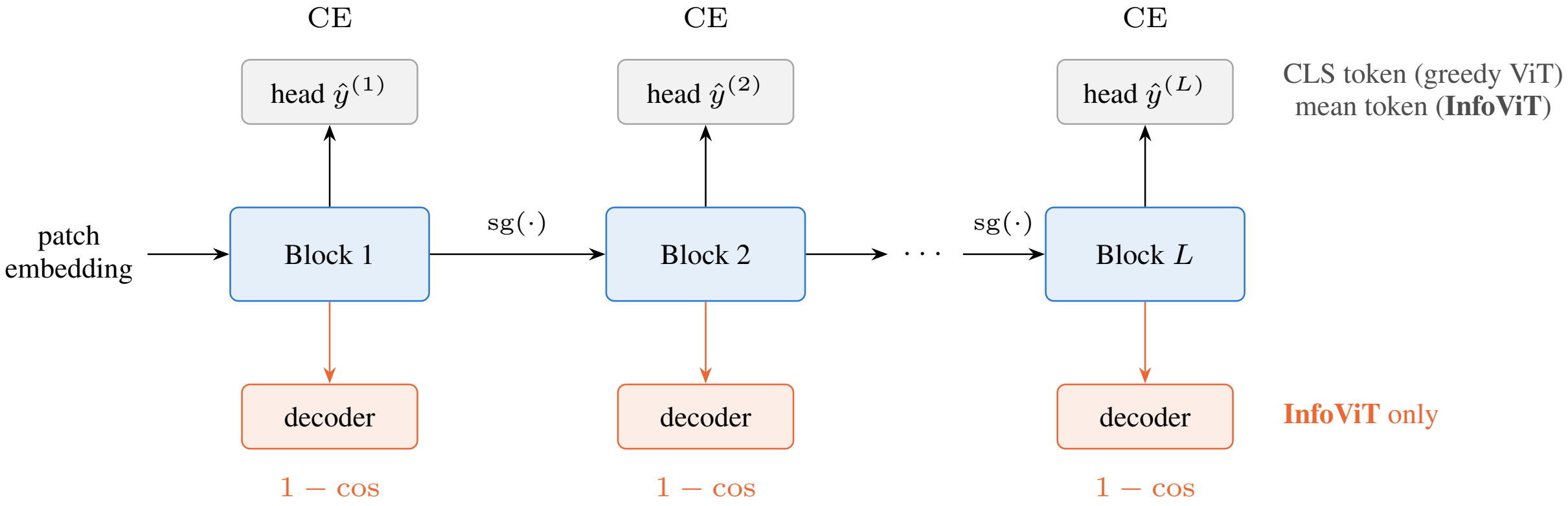
\begin{figure}[ht!]
  \centering
  \resizebox{\linewidth}{!}{% Greedy ViT / InfoViT. \input inside a figure environment; threadA/threadB colours come from roadmap.tex.
\definecolor{threadA}{HTML}{2A78D6}
\definecolor{threadB}{HTML}{EB6834}
\begin{tikzpicture}[
    >={Stealth[length=4pt]}, font=\scriptsize,
    blk/.style={draw=threadA, fill=threadA!12, rounded corners=2pt, minimum width=1.7cm, minimum height=0.8cm, align=center},
    hd/.style={draw=gray!70, fill=gray!10, rounded corners=2pt, minimum width=1.5cm, minimum height=0.55cm, align=center},
    dc/.style={draw=threadB, fill=threadB!12, rounded corners=2pt, minimum width=1.5cm, minimum height=0.55cm, align=center},
    io/.style={align=center},
  ]
  \node[io] (x) {patch\\embedding};
  \node[blk, right=0.7cm of x] (b1) {Block 1};
  \node[blk, right=1.5cm of b1] (b2) {Block 2};
  \node[io, right=0.7cm of b2] (d) {$\cdots$};
  \node[blk, right=0.7cm of d] (bL) {Block $L$};
  \draw[->] (x) -- (b1);
  \draw[->] (b1) -- node[above=1pt, font=\tiny] {$\sg(\cdot)$} (b2);
  \draw[->] (b2) -- (d);
  \draw[->] (d) -- node[above=1pt, font=\tiny] {$\sg(\cdot)$} (bL);
  \foreach \b/\i in {b1/1, b2/2, bL/L} {
    \node[hd, above=0.7cm of \b] (h\i) {head $\hat{y}^{(\i)}$};
    \node[io, above=0.15cm of h\i] (l\i) {$\CE$};
    \draw[->] (\b) -- (h\i);
    \node[dc, below=0.7cm of \b] (r\i) {decoder};
    \draw[->, threadB] (\b) -- (r\i);
    \node[io, below=0.12cm of r\i, text=threadB] {$1-\cos$};
  }
  \node[io, anchor=west, text=gray!60!black] at ([xshift=0.3cm]hL.east) {CLS token (greedy ViT)\\mean token (\infovit{})};
  \node[io, anchor=west, text=threadB] at ([xshift=0.3cm]rL.east) {\infovit{} only};
\end{tikzpicture}}
  \caption{Architecture of \infovit{} and Greedy ViT. Every transformer block receives a detached copy of the previous block's output and is trained with its own classification head (grey). \infovit{} adds a decoder that reconstructs the block input (orange). Heads read the CLS token in the greedy ViT and the mean of all tokens in \infovit{}.}
  \label{fig:vit_arch}
\end{figure}

\paragraph{Setup.}
The ViT has width 192, 3 heads, MLP width 768, and patch size 16 at $224 \times 224$ pixels; all models are trained
for 50 epochs with batch size 1024.

\begin{figure}[ht!]
  \centering
  \includegraphics[width=\linewidth]{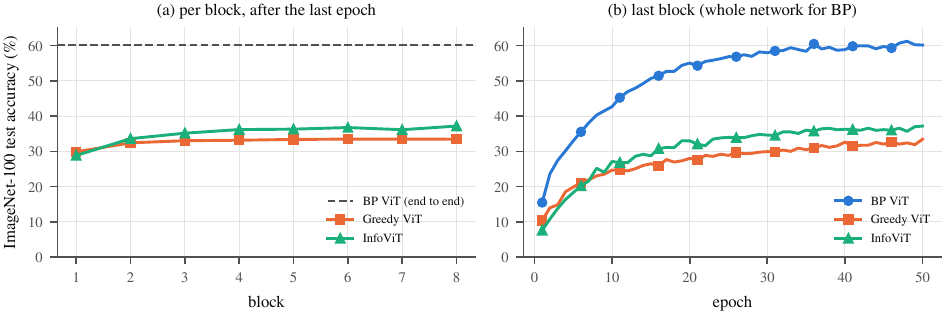}
  \caption{ImageNet-100. (left) Test accuracy of each ViT block's head after the last epoch; the dashed line is
  the end-to-end BP ViT. (right) Test accuracy per epoch of the last block (of the whole network for BP).}
  \label{fig:vit_blocks}
\end{figure}

\paragraph{Results.}
On ImageNet-100 the locally trained models remain far below back-propagation (\cref{tab:vit,fig:vit_blocks}):
\infovit{} reaches 37.2\% and the greedy ViT 33.4\%, against 60.2\% for the same ViT trained end to end. The gap is
already present early in training and widens throughout (\cref{fig:vit_blocks}b). Depth helps the local models only a
little: from block 1 to block 8, \infovit{} gains 8.4 points and the greedy ViT 3.5, most of it within the first three
or four blocks. \infovit{}, which differs from the greedy ViT in the reconstruction term and in the pooling of its heads, is 3.8
points better at the last block.

\begin{table}[ht!]
  \centering
  \caption{Top-1 test accuracy (\%) of the first block's head and of the final model (last block's head; the whole
  network for BP). ViT models with 8 blocks, width 192. 50 epochs on ImageNet-100.}
  \label{tab:vit}
  \small
  % Generated by scripts/figures_vit.py from data/; do not edit by hand.
\begin{tabular}{@{}lcc@{}}
\toprule
Model & Block 1 & Final \\
\midrule
BP ViT & --- & $\mathbf{60.2}$ \\
Greedy ViT & $\mathbf{29.9}$ & $33.4$ \\
InfoViT & $28.8$ & $37.2$ \\
\bottomrule
\end{tabular}

\end{table}

\paragraph{Analysis.}
The improvement with depth that \itmf{} showed in MLPs largely disappears in a transformer on a harder task. Each
block receives the same supervised task as the previous one, and once a block has solved it as well as its capacity
allows, the next block can do little more than copy its input; the reconstruction term slows this saturation but does
not prevent it. Stacking separately trained blocks with an identical objective, in other words, produces redundancy
rather than depth. This suggested trying the opposite design: one shared module applied repeatedly, with a sequence
of tasks that differ from step to step.

\begin{takeaway}
\textbf{Takeaway}: Greedily trained ViT blocks saturate after three or four blocks and stay more than 20 points below end-to-end training
on ImageNet-100; adding a reconstruction term delays the saturation but does not remove it.
\end{takeaway}

\subsection{Classification as Diffusion of Label Embeddings (\dcsm{})}
\label{sec:dcsm}

\paragraph{Motivation and hypothesis.}
Greedy stacks saturate because every block is a separate model that receives the same task. The alternative is a
single module applied repeatedly, where each application has a different, well-defined task. Diffusion models
\citep{ho2020denoising,song2021denoising} provide exactly such a sequence: denoising at decreasing noise levels, all
performed by one network, and diffusion has been used for classification and regression by refining a label
representation conditioned on the input \citep{han2022card}. \dcsm{} applies this idea on the hypersphere, where both
the image features and the class embeddings live \citep{mettes2019hyperspherical}. The hypothesis was that one
denoiser that iteratively refines a label embedding, conditioned on frozen image features, classifies at least as well
as a linear classifier on the same features.

\paragraph{Method.}
Labels are unit vectors $Y_0 = e(y) \in \Sph{d-1}$, $d=384$, and the image is represented by the normalised output $C$
of a frozen encoder. The forward process is projected back onto the sphere,
\begin{equation}
  Y_t = \frac{\sqrt{\bar\alpha_t}\, Y_0 + \sqrt{1-\bar\alpha_t}\,\epsilon}{\norm{\sqrt{\bar\alpha_t}\, Y_0 + \sqrt{1-\bar\alpha_t}\,\epsilon}_2},
  \qquad \hat{Y}_0 = f_\theta(Y_t, t, C), \qquad \hat{y} = \arg\max_k \hat{Y}_0^\top e(k),
  \label{eq:dcsm}
\end{equation}
and the denoiser $f_\theta$, a residual MLP with six blocks and adaptive layer normalisation conditioned on $t$ and
$C$ \citep{peebles2023scalable}, predicts the clean embedding directly; sampling takes deterministic DDIM-style steps
on the sphere from $t = 999$ to $t = 0$. We compared three training objectives: SupCon \citep{khosla2020supervised},
which contrasts the prediction $\hat{Y}_0$ against all class prototypes, initialised as the normalised class centroids
of the image features; InfoMax, which contrasts the noisy state $Y_t$ with the next state implied by the prediction
against the other examples of the batch; and InfoNCE with structured information dropout.

\begin{figure}[ht!]
  \centering
  \resizebox{\linewidth}{!}{% DCSM. \input inside a figure environment.
\definecolor{threadA}{HTML}{2A78D6}
\definecolor{threadB}{HTML}{EB6834}
\begin{tikzpicture}[
    >={Stealth[length=4pt]}, font=\scriptsize,
    box/.style={draw=threadA, fill=threadA!12, rounded corners=2pt, minimum width=1.9cm, minimum height=0.8cm, align=center},
    fz/.style={draw=gray!70, fill=gray!10, rounded corners=2pt, minimum width=1.9cm, minimum height=0.8cm, align=center},
    io/.style={align=center},
  ]
  \node[io] (x) {image $x$};
  \node[fz, right=0.6cm of x] (enc) {frozen encoder};
  \node[io, below=1.5cm of x] (y) {label $y$};
  \node[io, right=0.6cm of y] (y0) {$Y_0 = e(y)$};
  \node[io, right=1.6cm of y0] (yt) {$Y_t$};
  \node[box, right=1.0cm of yt] (f) {denoiser $f_\theta$\\ residual MLP};
  \node[io, right=1.0cm of f] (yh) {$\hat{Y}_0$};
  \node[io, right=0.8cm of yh] (out) {$\hat{y}=\arg\max_k \hat{Y}_0^\top e(k)$};
  \draw[->] (x) -- (enc);
  \draw[->] (y) -- (y0);
  \draw[->] (y0) -- node[above=1pt] {noise, $t$} (yt);
  \draw[->] (yt) -- (f);
  \draw[->] (f) -- (yh);
  \draw[->] (yh) -- (out);
  \draw[->] (enc.east) -| node[pos=0.25, above=1pt] {$C$} (f.north);
  \node[io, below=0.6cm of f] (t) {$t$};
  \draw[->] (t) -- (f);
  \draw[->, dashed, threadB] (yh.south) -- ++(0,-1.7cm) -| node[pos=0.25, below=1pt, text=threadB] {reverse step on $\Sph{d-1}$, $t = 999 \to 0$} (yt.south);
  \node[io, above=0.3cm of yh, text=gray!60!black] {loss: SupCon on $\hat{Y}_0$};
\end{tikzpicture}}
  \caption{Architecture of a\dcsm{}. The label embedding $Y_0 = e(y)$ is noised on the hypersphere to $Y_t$; a single denoiser $f_\theta$, conditioned on the timestep $t$ and on the frozen image features $C$, predicts the clean embedding $\hat{Y}_0$. At test time, the state is refined along the reverse chain from $t = 999$ to $t = 0$ (dashed), and the prediction is the class with the embedding closest to $\hat{Y}_0$.}
  \label{fig:dcsm_arch}
\end{figure}
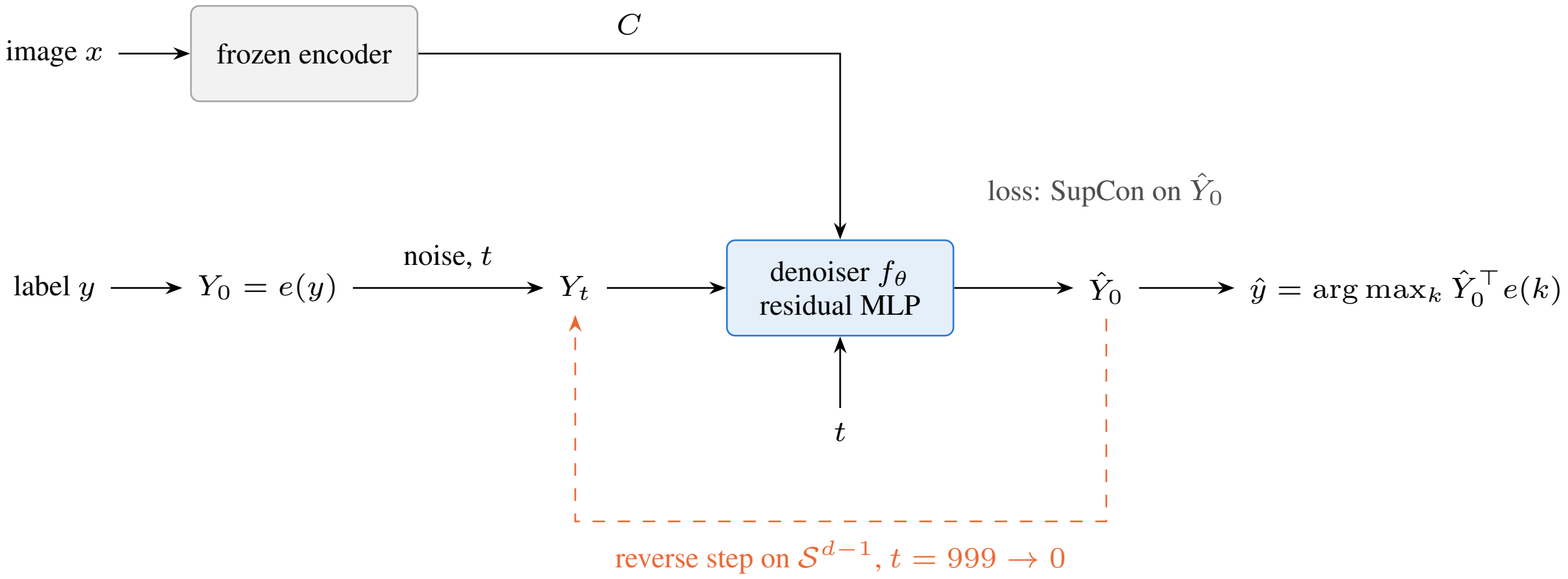

\paragraph{Setup.}
The encoder is a small ViT (4 blocks, width 384, patch size 2) pre-trained on CIFAR-100 for 100 epochs with
self-supervised InfoNCE and then frozen. Each denoiser is trained for 100 epochs with AdamW on CIFAR-100 and evaluated
on 10{,}240 test images.

\begin{figure}[ht!]
  \centering
  \includegraphics[width=\linewidth]{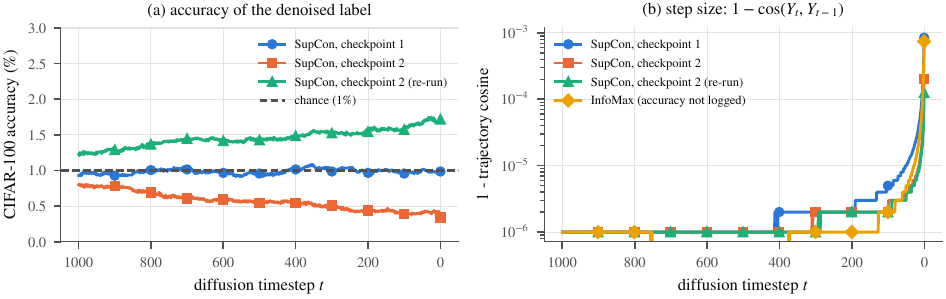}
  \caption{\dcsm{} on CIFAR-100 along the reverse chain, from pure noise ($t=999$, left) to the prediction ($t=0$,
  right); one curve per evaluation run on 10{,}240 test images. (left) Accuracy of the class whose embedding is closest
  to the denoiser's estimate $\hat{Y}_0$ at step $t$; chance is 1\%. SupCon models, three evaluations (sampling is stochastic). (right) Size of each reverse step, $1-\cos(Y_t, Y_{t-1})$; the cosine is logged with a
  resolution of about $10^{-6}$. The InfoNCE run diverged during
  training and was not evaluated.}
  \label{fig:dcsm}
\end{figure}

\paragraph{Results.}
No objective produced a usable classifier (\cref{fig:dcsm}). The SupCon models reach 0.99\%, 0.34\% and 1.72\% at the end of the reverse chain, against a chance level of 1\%.
The InfoNCE variant diverged after 7 epochs (training loss $-899$) and was not evaluated. The reverse process hardly
moves the state: the cosine between consecutive states is at least 0.9992 at every step and at least 0.99999 for
$t \geq 50$, so almost the whole trajectory is a fixed point, and the few visible steps occur at the very end. The
accuracy is at chance at every step, including the first one from pure noise. With SupCon, the prototypes are the
class centroids of the same image features, so a denoiser that simply passed the context $C$ through would classify
as well as a nearest-centroid classifier on the frozen features.

\paragraph{Analysis.}
The denoiser ignores both of its inputs: its estimate does not depend on the context, and the state it refines
does not change. We did not manage to isolate the cause. 
%before stopping the line after about two weeks. 
We realized, however, that two properties of the design make such a collapse easy. On
the sphere, a noisy label carries little information about the clean one except at the lowest noise levels, so for
almost all $t$ the best the network can do from $Y_t$ alone is to output a constant, and nothing forces it to use $C$
instead. And every objective we used depends only on inner products, so it is invariant to rotations of the
embedding space; this invariance of contrastive objectives on the hypersphere became the starting point of the
symmetry-breaking work in \grim{}, which is described next.

\begin{takeaway}
\textbf{Takeaway}: Iterative refinement of a label embedding by one shared denoiser did not learn to classify at all: the reverse process
stays at a fixed point, and the predictions are at chance.
\end{takeaway}

\subsection{Greedy Recurrent Self-Supervised Encoder (\grim{})}
\label{sec:grim}

\paragraph{Motivation and hypothesis.}
The greedy ViT saturated because its blocks are separate models that all receive the same task, and \dcsm{}
failed because the iterated state, the label, carried no information for the denoiser to refine. \grim{} moves the
iteration into the representation and drops the labels: an adapter maps the image onto the unit hypersphere, and one
shared encoder is then applied $T$ times, each step trained with its own self-supervised InfoNCE loss
\citep{oord2018representation,chen2020simple} and without back-propagation through earlier steps. Such a model has a
constant parameter count, a training memory that does not grow with depth, and supports elastic inference: it can stop
at any step. Our hypothesis was that the representation improves with the number of steps.

\begin{figure}[ht!]
  \centering
  \begin{subfigure}[b]{0.66\linewidth}
    \centering
    \includegraphics[width=\linewidth]{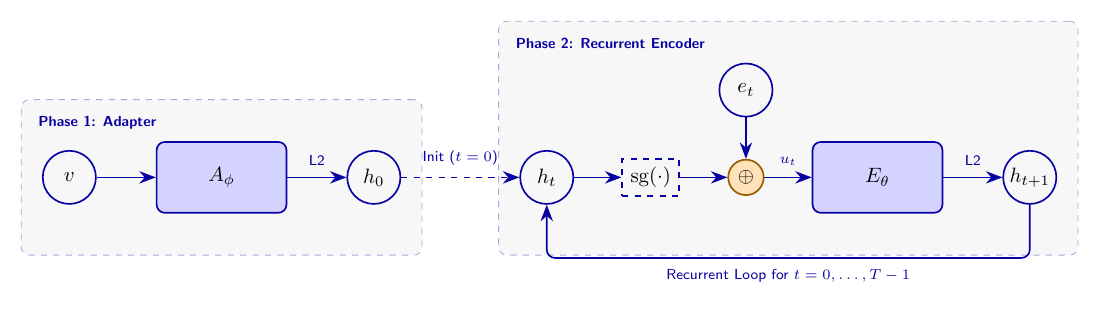}
    \caption{Adapter and recurrent encoder.}
  \end{subfigure}\hfill
  \begin{subfigure}[b]{0.3\linewidth}
    \centering
    \includegraphics[width=\linewidth]{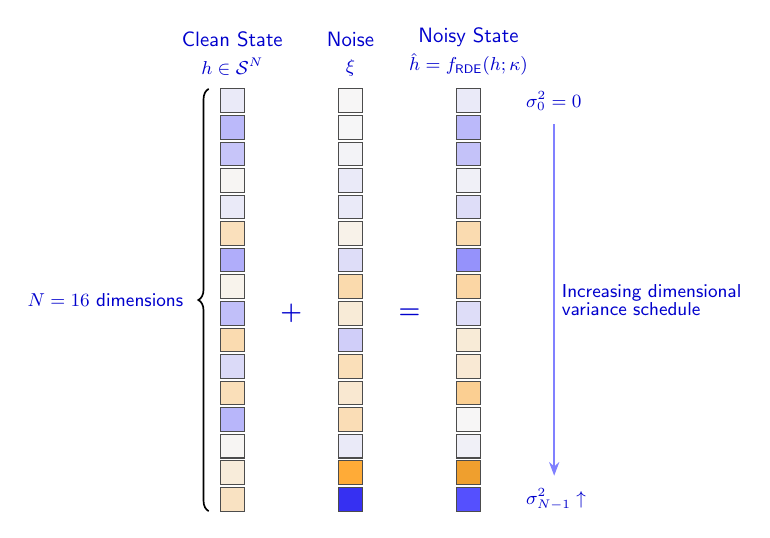}
    \caption{RDE.}
  \end{subfigure}
  \caption{Architecture of \grim{}. (a) The adapter $A_\phi$ maps the view $v$ to the sphere; the shared encoder $E_\theta$ then reads
  a detached copy of the state together with the step embedding $e_t$ and writes the next state. (b) Representation
  dimensional encoding: each coordinate of the state receives noise whose variance grows with the coordinate index, so
  that coordinates are no longer interchangeable.}
  \label{fig:grim_arch}
\end{figure}

\paragraph{Method.}
Let $h_0 = A_\phi(x)/\norm{A_\phi(x)}_2$ be the adapter output for an augmented view $x$, $e_t$ an embedding of the
step index, and $\oplus$ concatenation. Each step reads a detached copy of the current state, and its loss sees only
that step's output:
\begin{gather}
  h_{t+1} = \frac{E_\theta\big(\sg(h_t) \oplus e_t\big)}{\norm{E_\theta\big(\sg(h_t) \oplus e_t\big)}_2},
  \qquad \Lloc^{(t+1)} = \Linfo\big(f_{\mathrm{RDE}}(h_{t+1}; \kappa)\big),
  \label{eq:grim} \\
  f_{\mathrm{RDE}}(h;\kappa) = \frac{h+\xi}{\norm{h+\xi}_2}, \qquad \xi_d \sim \mathcal{N}\big(0, e^{-\kappa_d}\big).
  \label{eq:rde}
\end{gather}
InfoNCE depends only on inner products, so it is invariant to any orthogonal transformation of the embedding; with a
shared encoder, nothing prevents successive steps from expressing the same information in different bases. The
Representation Dimensional Encoding (RDE) of \cref{eq:rde} was designed to remove this freedom: it perturbs each
coordinate with its own, learned noise level before the loss, so that coordinates are no longer interchangeable.
Training has two phases: the adapter is pre-trained with InfoNCE and frozen, then the encoder is trained step by step
(\cref{fig:grim_arch}).

\subsubsection*{Breaking the rotational symmetry}
Before relying on RDE inside the recurrent model, we tested in a simpler setting whether any symmetry-breaking
regime makes coordinates identifiable. Each regime trains two MLP encoders from independent initialisations on
CIFAR-10, each with its own InfoNCE loss; if the regime breaks the $O(N)$ symmetry, the two encoders should agree on
their coordinates. We compared additive RDE with a closed-form variance compensation of the logits, multiplicative
log-normal noise (independent per dimension or cumulative along the dimension index), explosive AR(1) and
heteroscedastic random-walk noise, nested dropout \citep{rippel2014learning} (shared or independent across views),
and Matryoshka losses \citep{kusupati2022matryoshka}. \Cref{tab:grim_ablation} shows that most regimes leave the two
encoders as unrelated as plain InfoNCE (normalised distance $\approx 2$). The distance drops only for additive RDE
(0.46), which achieves agreement by collapse (effective rank 5.0, linear probe 28.5\% against 37.9\%), for the
heteroscedastic random walk (0.69, probe 31.6\%), and, in the first 8 dimensions only, for explosive AR(1) (1.06), which
also has the best probe (40.3\%). Matryoshka and the cumulative multiplicative noise concentrate the most information
in the leading coordinates (32.2\% and 29.5\% with 8 of 128 dimensions, against 24.4\%). The regimes therefore order
the coordinates by importance, but they do not make two independently trained models agree on them.

\begin{table}[ht!]
  \centering
  \caption{Symmetry-breaking regimes on CIFAR-10 (MLP encoder, 128-d embedding on the sphere, 30 epochs).
  Each regime trains two encoders from independent initialisations, each with its own InfoNCE loss. Linear probe:
  accuracy of a linear classifier on the first $k$ coordinates of one encoder. Cross-model distance: mean squared
  distance between the two encoders' normalised first-$k$ coordinates on the same test images (0: identical
  coordinates; 2: unrelated). Eff.\ rank: exponential of the entropy of the normalised singular values.}
  \label{tab:grim_ablation}
  \small
  % Generated by scripts/figures_grim.py from data/; do not edit by hand.
\begin{tabular}{@{}lcccccc@{}}
\toprule
 & \multicolumn{3}{c}{Linear probe (\%), first $k$ dims} & \multicolumn{2}{c}{Cross-model distance} &  \\
\cmidrule(lr){2-4}\cmidrule(lr){5-6} Regime & $k=128$ & $k=32$ & $k=8$ & $k=128$ & $k=8$ & Eff.\ rank \\
\midrule
Plain InfoNCE & $37.9$ & $33.4$ & $24.4$ & $2.03$ & $1.89$ & $21.4$ \\
Additive RDE (variance-compensated) & $28.5$ & $26.2$ & $20.2$ & $0.46$ & $0.59$ & $5.0$ \\
Multiplicative log-normal RDE & $39.2$ & $\mathbf{36.5}$ & $29.4$ & $2.07$ & $2.50$ & $26.4$ \\
Cumulative multiplicative RDE & $35.1$ & $32.0$ & $29.5$ & $1.91$ & $1.64$ & $19.3$ \\
Explosive AR(1) noise & $\mathbf{40.3}$ & $33.6$ & $24.8$ & $1.70$ & $1.06$ & $25.8$ \\
Heteroscedastic random walk & $31.6$ & $27.9$ & $20.9$ & $0.69$ & $0.27$ & $16.3$ \\
Nested dropout & $33.0$ & $25.9$ & $16.7$ & $2.51$ & $3.78$ & $30.7$ \\
Independent nested dropout & $36.2$ & $33.2$ & $25.0$ & $2.11$ & $2.15$ & $20.9$ \\
Matryoshka & $37.4$ & $35.4$ & $\mathbf{32.2}$ & $2.09$ & $2.20$ & $25.0$ \\
\bottomrule
\end{tabular}

\end{table}

\subsubsection*{Spatial recurrent ResNet and objective ablations}
\begin{figure}[ht!]
  \centering
  \includegraphics[width=\linewidth]{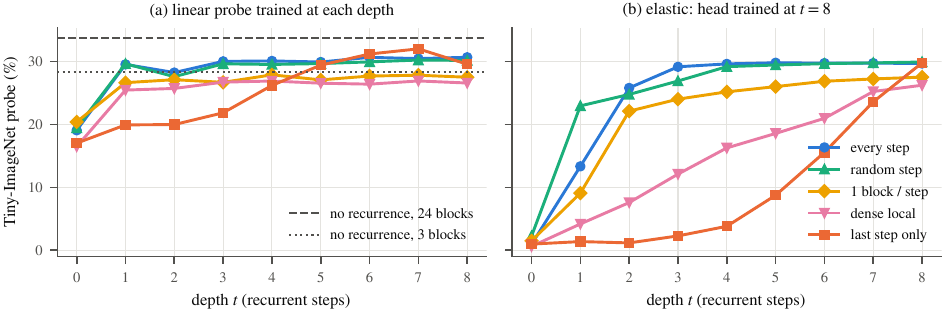}
  \caption{\srr{} on Tiny-ImageNet, probe on the $f$ features versus depth. (a) A linear probe trained
  at each depth; horizontal lines: non-recurrent networks with 24 and 3 blocks. (b) Elastic probe: one head trained
  at $t=8$ and applied at every depth.}
  \label{fig:grim_srr_depth}
\end{figure}

The light adapter compresses a $64 \times 64$ image into one vector before any recurrence, which caps what later steps
can recover. The spatial recurrent ResNet (\srr{}), a variant introduced here, keeps the state spatial instead. It
implements earlier weight-tied residual networks \citep{liao2016bridging,schwarzschild2021can}: a convolutional stem maps
the image to a $256 \times 16 \times 16$ feature map, and one shared, step-conditioned stack of three residual
convolutional blocks is applied $T = 8$ times; a projection head maps the state at every step to a 1024-dimensional
sphere for InfoNCE. To isolate the objective from the greedy training, \srr{} back-propagates through the recurrence: the losses at the individual steps act as deep supervision of a weight-shared network rather than as local
objectives. All variants train for 100 epochs on Tiny-ImageNet. \Cref{tab:grim_srr,fig:grim_srr_depth} report the
outcome.

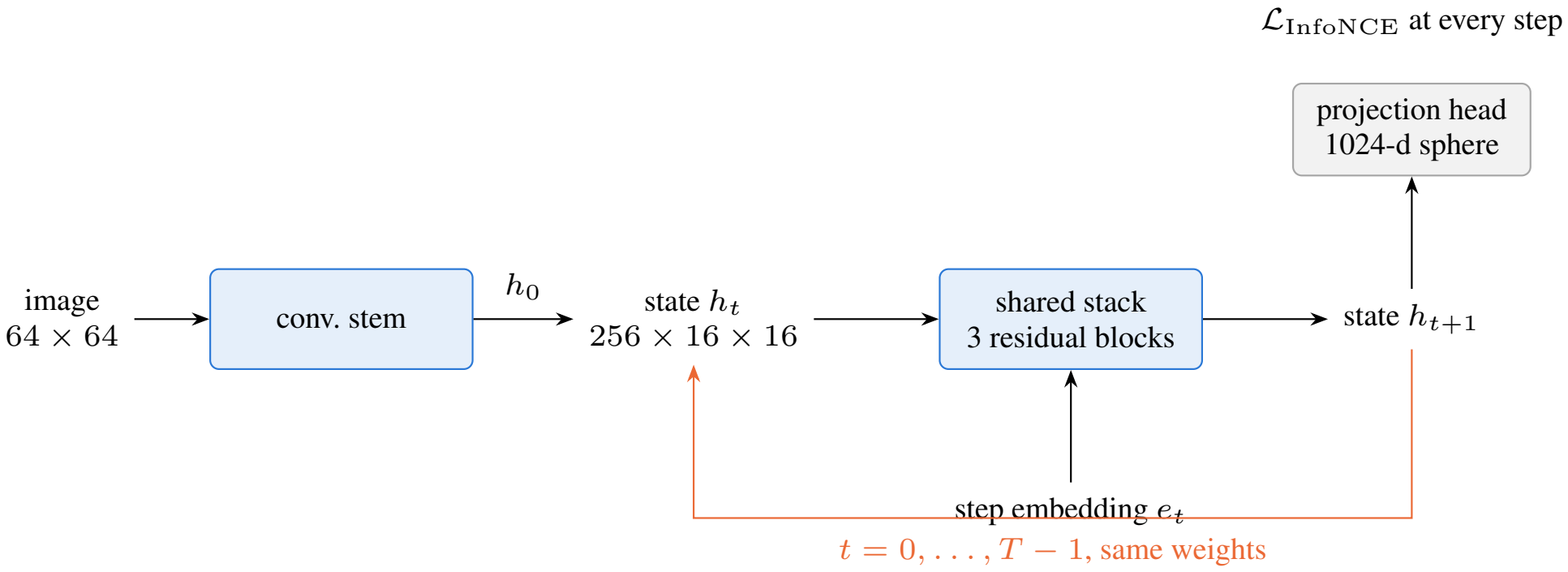
\begin{figure}[ht!]
  \centering
  \resizebox{.8\linewidth}{!}{% Spatial recurrent ResNet (SRR). \input inside a figure environment.
\definecolor{threadA}{HTML}{2A78D6}
\definecolor{threadB}{HTML}{EB6834}
\begin{tikzpicture}[
    >={Stealth[length=4pt]}, font=\scriptsize,
    box/.style={draw=threadA, fill=threadA!12, rounded corners=2pt, minimum width=2.1cm, minimum height=0.8cm, align=center},
    hd/.style={draw=gray!70, fill=gray!10, rounded corners=2pt, minimum width=1.9cm, minimum height=0.6cm, align=center},
    io/.style={align=center},
  ]
  \node[io] (x) {image\\$64\times64$};
  \node[box, right=0.6cm of x] (stem) {conv.\ stem};
  \node[io, right=0.8cm of stem] (h) {state $h_t$\\$256\times16\times16$};
  \node[box, right=1.0cm of h] (rec) {shared stack\\3 residual blocks};
  \node[io, right=1.0cm of rec] (h1) {state $h_{t+1}$};
  \node[io, below=0.9cm of rec] (e) {step embedding $e_t$};
  \node[hd, above=0.9cm of h1] (ph) {projection head\\1024-d sphere};
  \node[io, above=0.25cm of ph] {$\Linfo$ at every step};
  \draw[->] (x) -- (stem);
  \draw[->] (stem) -- node[above=1pt] {$h_0$} (h);
  \draw[->] (h) -- (rec);
  \draw[->] (rec) -- (h1);
  \draw[->] (e) -- (rec);
  \draw[->] (h1) -- (ph);
  \draw[->, threadB] (h1.south) -- ++(0,-1.35cm) -| node[pos=0.25, below=1pt, text=threadB] {$t = 0, \dots, T-1$, same weights} (h.south);
\end{tikzpicture}}
  \caption{Architecture of \srr{}. A convolutional stem produces a spatial state; one shared, step-conditioned stack of residual blocks is applied $T = 8$ times, and a projection head applies the contrastive loss to the state at every step.}
  \label{fig:srr_arch}
\end{figure}

\subsubsection*{Hypersphere \grim{} with light and strong adapters}
\begin{figure}[ht!]
  \begin{subfigure}[t]{0.49\linewidth}
    \vspace{0pt}
    \centering
    \includegraphics[width=\linewidth]{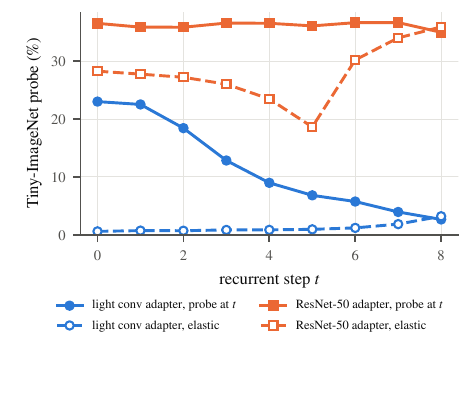}
    \caption{Hypersphere \grim{}: probe per recurrent step.}
    \label{fig:grim_adapters}
  \end{subfigure}\hfill
  \begin{subfigure}[t]{0.49\linewidth}
    \vspace{0pt}
    \centering
    \includegraphics[width=\linewidth]{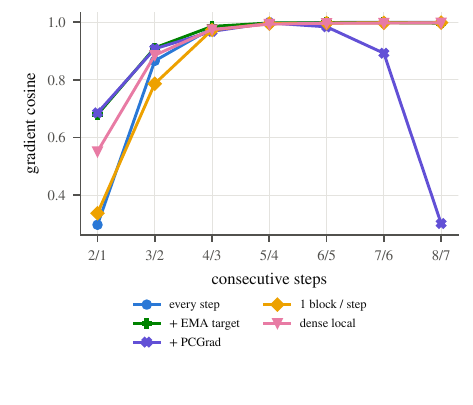}
    \caption{\srr{}: cosine between consecutive step gradients.}
    \label{fig:grim_grad}
  \end{subfigure}
  \caption{Tiny-ImageNet. (a) Linear probe trained at step $t$ (solid) and elastic probe, trained at
  $t=8$ and applied at step $t$ (dashed), for a light convolutional and a ResNet-50 adapter. (b) Cosine between the
  shared-weight gradients of the losses at consecutive steps, at the end of training, for the \srr{} variants that
  have a loss at every step (\cref{tab:grim_srr}); the fraction of conflicting (negative cosine) step pairs is 0 in
  all of them.}
  \label{fig:grim_steps}
\end{figure}

On Tiny-ImageNet \citep{le2015tiny}, we trained the recurrent encoder (state dimension $N = 2048$, $T = 8$ steps) after
200 epochs of adapter pre-training (\cref{app:hparams}). Steps are trained in stages of 30 epochs: stage $t$ trains the shared
encoder with InfoNCE at the newest step, while a teacher-forced mean-squared term keeps its outputs at the earlier
steps close to those of a frozen copy from the previous stage, so that the shared weights do not forget them. Each
step moves the state along a geodesic of the sphere by a bounded angle. These runs do not use RDE.
\Cref{fig:grim_adapters} shows the outcome for two adapters. With a light convolutional adapter, the linear probe falls
from 23.0\% at $t = 0$ to 2.7\% at $t = 8$, and the InfoNCE loss of the newest step rises from 3.17 (stage 1) to 5.56
(stage 7): the shared encoder cannot serve all steps at once. With a ResNet-50 adapter \citep{he2016deep}, the loss
stays between 1.52 and 1.75, and the probe is flat (35.9--36.7\% for $t \leq 7$, 35.0\% at $t = 8$), so the steps
neither help nor hurt. The elastic probe, a head trained at $t = 8$ and applied at earlier steps, reads only
0.6--3.2\% with the light adapter and 18.6--35.9\% with the ResNet-50 adapter: even when the probe is flat, the steps
change the coordinate system, which rules out elastic inference with a single head.

The probe improves only at the first step: it rises from 19.1\% at the stem to 29.5\% and then stays flat
(30.7\% at $t = 8$). Neither stationary targets (EMA), nor removing conflicting gradient components (causal PCGrad
\citep{yu2020gradient}), nor a temperature schedule, nor a loss at one random step moves the best probe by more than
one point, which is within the noise. The gradients explain why
(\cref{fig:grim_grad}): with the plain every-step loss the cosine between the gradients of consecutive steps is 0.30
for the first pair, 0.87 for the second and at least 0.979 afterwards, and no pair ever conflicts. Beyond the second
step, every step asks the shared weights for the same change. With PCGrad alone, the last pair decorrelates (cosine
0.30) without any effect on accuracy. The variants that do differ are worse. A dense, spatially local InfoNCE lowers the probe (26.9\%),
and a single block per step lowers it by about three points. A loss at the last step only is the best recurrent variant
(32.0\%), but its intermediate steps are not usable: the elastic probe is 3.8\% at $t = 4$ against 29.6\% for the
every-step loss. The non-recurrent network with eight times as many blocks (32.9M instead of 5.3M parameters) is
better than every recurrent variant (33.7\% on $f$, 35.4\% on $h$).

\begin{table}[ht!]
  \centering
  \caption{Spatial recurrent ResNet (\srr{}) on Tiny-ImageNet, 100 epochs; 8 recurrent steps with 3
  convolutional blocks each unless stated. Linear probe on the pooled pre-projection features ($f$) at the stem
  ($t=0$), the deepest step, and the best step; Best ($h$): best step for the unit-norm embedding that the loss sees.
  Elastic: a head trained at the deepest step and applied at $t=4$. The non-recurrent networks have a single step.}
  \label{tab:grim_srr}
  \small
  % Generated by scripts/figures_grim.py from data/; do not edit by hand.
\begin{tabular}{@{}lcccccc@{}}
\toprule
 &  & \multicolumn{4}{c}{Linear probe (\%)} &  \\
\cmidrule(lr){3-6} Variant & Params (M) & Stem & Deepest & Best & Best ($h$) & Elastic $t{=}4$ \\
\midrule
Loss at every step & $5.3$ & $19.1$ & $30.7$ & $30.7$ & $29.9$ & $\mathbf{29.6}$ \\
\quad + EMA target & $5.3$ & $18.9$ & $30.1$ & $30.4$ & $29.8$ & $29.1$ \\
\quad + causal PCGrad & $5.3$ & $18.8$ & $30.2$ & $30.5$ & $30.0$ & $29.2$ \\
\quad + EMA + PCGrad & $5.3$ & $18.8$ & $29.0$ & $29.9$ & $29.6$ & $28.1$ \\
\quad + temperature schedule & $5.3$ & $18.7$ & $30.1$ & $30.1$ & $30.4$ & $26.4$ \\
\midrule
Loss at a random step & $5.3$ & $19.4$ & $30.2$ & $30.2$ & $29.3$ & $29.2$ \\
Dense local InfoNCE & $5.5$ & $16.5$ & $26.6$ & $26.9$ & $25.4$ & $16.3$ \\
One block per step & $2.7$ & $\mathbf{20.4}$ & $27.5$ & $27.9$ & $27.7$ & $25.2$ \\
\midrule
Loss at the last step only & $5.3$ & $17.0$ & $29.6$ & $32.0$ & $31.1$ & $3.8$ \\
No recurrence, 3 blocks & $5.3$ & $19.6$ & $28.4$ & $28.4$ & $29.6$ & --- \\
No recurrence, 24 blocks & $32.9$ & $18.4$ & $\mathbf{33.7}$ & $\mathbf{33.7}$ & $\mathbf{35.4}$ & --- \\
\bottomrule
\end{tabular}

\end{table}

\paragraph{Analysis.}
The failures of \grim{} do not come from the symmetry it was designed around: breaking the rotational symmetry did not
make coordinates identifiable across models (\cref{tab:grim_ablation}), and the recurrent model fails with or without it. They come from
redundancy. Every step solves the same InfoNCE problem on nearly the same input, so once the first step has solved it,
later steps receive gradients that point in the same direction and have no new work to do. With a weak adapter, the
shared encoder cannot even preserve what the first step found; with a strong adapter or a spatial state, the later
steps are idle. The only intervention that helps, a loss at the last step, abandons both the locality and the elastic
inference that motivated the design, and an ordinary deeper network still does better. Symmetry, however, did turn
out to matter in a different place: where two \emph{separately trained} models must agree, which is the subject of
the next experiment.

\begin{takeaway}
\textbf{Takeaway}: A shared recurrent step trained with the same contrastive loss at every step has nothing new to learn after the first
step; only the first step improves the representation, and the only fix that helps gives up locality and elastic
inference.
\end{takeaway}

\subsection{Symmetry Breaking for Federated Contrastive Learning (\fedsym{})}
\label{sec:fedsym}

\begin{figure}[ht!]
  \centering
  \resizebox{.7\linewidth}{!}{% FedSym: shared asymmetric prior and federated averaging. \input inside a figure environment.
\definecolor{threadA}{HTML}{2A78D6}
\definecolor{threadB}{HTML}{EB6834}
\begin{tikzpicture}[
    >={Stealth[length=4pt]}, font=\scriptsize,
    cl/.style={draw=threadA, fill=threadA!12, rounded corners=2pt, minimum width=2.2cm, minimum height=0.7cm, align=center},
    sv/.style={draw=gray!70, fill=gray!10, rounded corners=2pt, minimum width=2.4cm, minimum height=1.0cm, align=center},
    io/.style={align=center},
    cell/.style={draw=gray!60, fill=white, minimum size=0.2cm, inner sep=0pt},
  ]
  % weight matrix with the frozen prior entries
  \foreach \r in {0,...,5} \foreach \c in {0,...,7} {
    \node[cell] at (0.2*\c, -0.2*\r) {};
  }
  \foreach \r/\c in {0/2,0/5,1/0,1/6,2/3,2/7,3/1,3/4,4/2,4/6,5/0,5/5} {
    \node[cell, fill=threadB, draw=threadB!70!black] at (0.2*\c, -0.2*\r) {};
  }
  \node[io] at (0.7, 0.4) {shared prior};
  \node[io, text=threadB] at (0.7, -1.4) {frozen entries};
  \node[cl] (c2) at (4.2, -0.5) {client 2};
  \node[cl, above=0.35cm of c2] (c1) {client 1};
  \node[cl, below=0.55cm of c2] (c3) {client $K$};
  \node[io] at ($(c2)!0.5!(c3)$) {$\vdots$};
  \node[sv] (avg) at (8.0, -0.5) {average\\$\sum_k w_k \theta_k$};
  \foreach \c in {c1,c2,c3} {
    \draw[->, threadB] (1.75,-0.5) -- (\c.west);
    \draw[->] (\c.east) -- (avg.west);
  }
  \draw[->, dashed, gray!70!black] (avg.north) -- ++(0,1.4cm) -| node[pos=0.25, above=1pt] {next round} (c1.north);
\end{tikzpicture}}
  \caption{Architecture of \fedsym{}. All clients share the same frozen prior (orange entries of a weight matrix) and train the remaining weights locally; the server averages the client models, and the next round starts from the average.}
  \label{fig:fedsym_arch}
\end{figure}
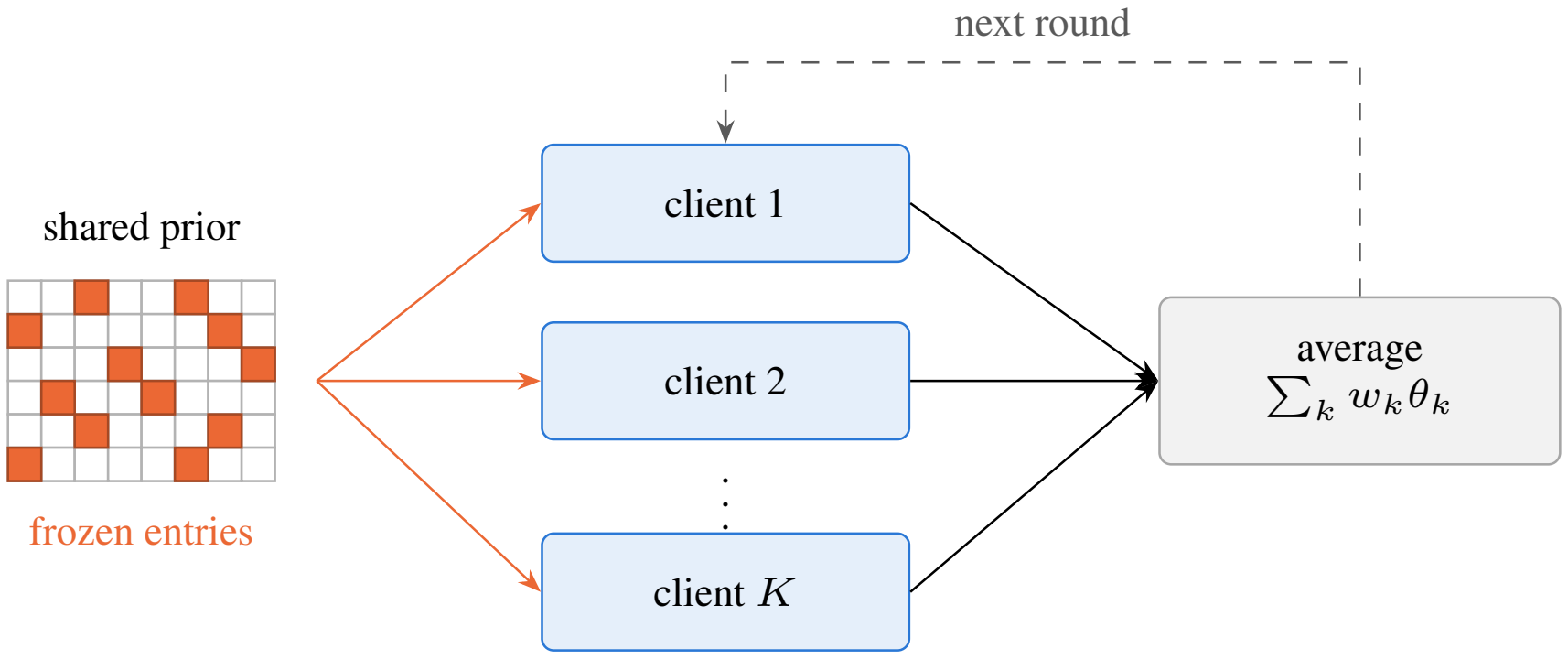

\paragraph{Motivation and hypothesis.}
Within a single recurrent encoder, breaking the symmetries of InfoNCE changed nothing (\cref{sec:grim}), because no
two copies of the model ever have to agree. Federated learning is the setting where they do. An MLP trained with
InfoNCE has exact symmetries: hidden units can be permuted, and the embedding can be rotated by any orthogonal map,
without changing the loss. Clients that train long enough on their own may drift to different members of the same
orbit, and FedAvg \citep{mcmahan2017communication} then averages weights that do not correspond. Our hypothesis was
that a shared asymmetric prior, built into the architecture of every client (\Cref{fig:fedsym_arch}), removes this ambiguity, makes
client models mergeable without alignment, and thereby improves FedAvg.

\paragraph{Method.}
For client models $\theta_k$ with weights $w_k \propto n_k$, evaluated on fixed augmented test views, we measure
everything lost by averaging, and the part of it due to the symmetries:
\begin{equation}
  \MP = \Lloc\Big(\sum_k w_k \theta_k\Big) - \sum_k w_k\, \Lloc(\theta_k),
  \qquad
  \SG = \Lloc(\bar\theta) - \Lloc(\bar\theta^{\mathrm{al}}),
  \label{eq:mp}
\end{equation}
where $\Lloc$ is the InfoNCE test loss in nats, $\bar\theta = \sum_k w_k \theta_k$ is the naive average of the client
models and $\bar\theta^{\mathrm{al}} = \sum_k w_k\, \pi_k(\theta_k)$ is the aligned average. The map $\pi_k$ brings
client $k$ to the coordinates of a reference client: it permutes the hidden units of every layer, matched by the
Hungarian algorithm on activation correlations, and then applies an orthogonal rotation to the embedding (orthogonal
Procrustes). The alignment is a heuristic oracle, so $\SG$ is a lower bound on the symmetry-induced loss; for an
asymmetric network the symmetries are no longer exact and $\SG < 0$ means that alignment is unnecessary. All variants
use the same construction on every client. The symmetry-breaking mechanisms are: per-unit dropout rates (spread over
$[0, 0.2]$) and per-unit learning-rate multipliers (in $[1/4, 4]$); \wasym{} \citep{lim2024empirical}, which freezes
10\% of every weight row to unit-specific random values of scale 4; a banded \wasym{} whose frozen values vary
smoothly across neighbouring units; fixed per-unit leaky-ReLU slopes in $[0, 0.5]$ (activation slope); residual
connections with an identity, random or diagonal skip; and combinations. A control draws a private prior for each
client instead of a shared one.

\paragraph{Setup.}
The encoder is an MLP (input--3072--512--512, then a projection head 512--128), trained with Adam ($10^{-3}$), batch
256, InfoNCE with $\tau = 0.1$ and SimCLR augmentations on MNIST, Fashion-MNIST and CIFAR-10 (the first layer has
784 inputs on the greyscale datasets). We probe the 512-dimensional representation with a linear classifier. Federated
runs use 10 clients with full participation, IID data or Dirichlet label skew with $\alpha = 0.1$, client-size
weighting, and an optimiser reset every round. The one-shot setting merges, once, 4 clients that start from
independent initialisations and train for 20 epochs on IID data, which exposes the symmetries fully.

\subsubsection*{Merge penalty and symmetry gap}
With frequent synchronisation, the symmetries do not matter. In FedAvg with one local epoch per round, the final merge penalty is
negative on every dataset ($-0.30$, $-0.33$ and $-0.31$ nats on MNIST, Fashion-MNIST and CIFAR-10) and the symmetry
gap is zero: the average is better than the clients. With independent initialisations, however, a single merge raises the
loss by 6.05, 4.82 and 3.83 nats; the symmetry gap accounts for 71\%, 72\% and 82\% of it, almost entirely through
permutations of hidden units (the rotation part is at most 0.12 nats). On Fashion-MNIST, the merged model's linear
probe (82.2\%) falls below that of the randomly initialised network (84.8\%). The symmetry is therefore real, but it
is only visited when clients do not share a recent starting point.

\subsubsection*{Merging symmetric and asymmetric models}
\begin{figure}[ht!]
  \centering
  \includegraphics[width=\linewidth]{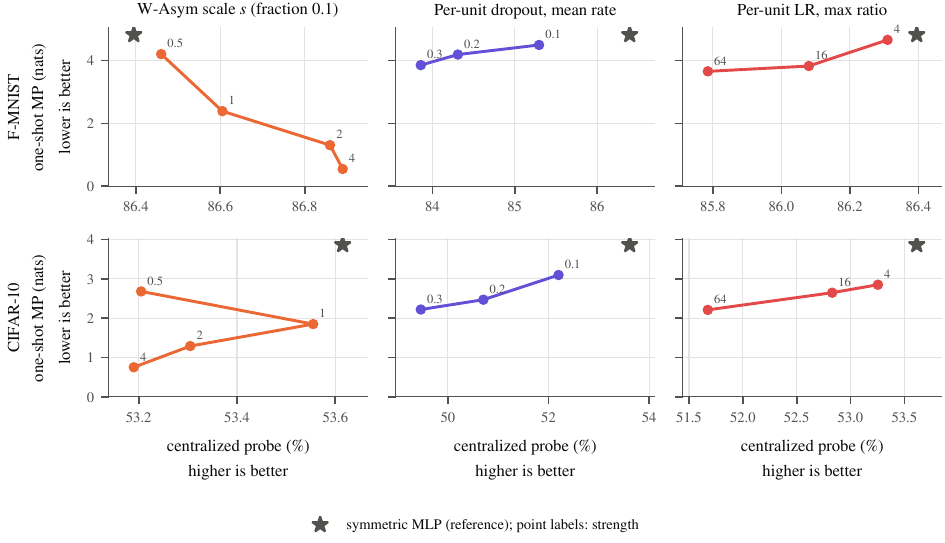}
  \caption{Effect of the strength of the asymmetry on accuracy and mergeability, for Fashion-MNIST (top) and
  CIFAR-10 (bottom). Each panel varies the strength of one symmetry-breaking mechanism; the point labels give the
  strength. $x$: linear-probe accuracy of the model trained centrally (higher is better). $y$: merge penalty of the
  one-shot merge in nats (lower is better). Points towards the bottom right are therefore better. The star is the
  symmetric MLP. Setting as in \cref{tab:fedsym_oneshot}, 20 epochs.}
  \label{fig:fedsym_strength}
\end{figure}

\Cref{tab:fedsym_oneshot} compares the mechanisms in the one-shot setting. Per-unit dropout, learning rates, and
activation slopes leave most of the penalty in place. \wasym{} removes most of it, from 4.82 to 0.55 nats on
Fashion-MNIST and from 3.82 to 0.73 on CIFAR-10, at a centralized probe within 0.4 points of the symmetric MLP, and
its symmetry gap becomes negative: the clients already agree on their units (51\% and 15\% of the units are matched
to themselves on Fashion-MNIST and CIFAR-10, against at most 0.3\% without the prior). Adding activation slopes gives
the most mergeable models (0.39 and 0.43 nats). The effect requires a \emph{shared} prior: with a private prior per
client, the penalty is 4.00, 2.93 and 2.47 nats on MNIST, Fashion-MNIST and CIFAR-10. \Cref{fig:fedsym_strength}
shows the trade-off for each mechanism. Raising the \wasym{} scale from 0.5 to 4 lowers the penalty monotonically on both
datasets (4.20 to 0.55 and 2.68 to 0.75 nats) while the centralized probe drops by at most 0.4 points; stronger dropout or
learning-rate asymmetry lowers the accuracy and removes little of the penalty.

\begin{table}[ht!]
  \centering
  \caption{One-shot merge of four independently initialised clients (IID, 20 local epochs, one plain average);
  mean $\pm$ std. Central probe: linear-probe accuracy (\%) of the same model trained
  centrally. $\MP$: merge penalty, $\SG$: symmetry gap (\cref{eq:mp}), in nats of the InfoNCE test loss; a negative
  $\SG$ means that aligning the clients before averaging makes the merge worse. Top: no shared prior; bottom: shared
  \wasym{} prior (scale 4, 10\% of the weights).}
  \label{tab:fedsym_oneshot}
  \small
  \resizebox{\linewidth}{!}{% Generated by scripts/figures_fedsym.py from data/; do not edit by hand.
\begin{tabular}{@{}lcccccc@{}}
\toprule
 & \multicolumn{3}{c}{F-MNIST} & \multicolumn{3}{c}{CIFAR-10} \\
\cmidrule(lr){2-4}\cmidrule(lr){5-7} Variant & Central probe & $\MP$ & $\SG$ & Central probe & $\MP$ & $\SG$ \\
\midrule
Symmetric & $86.7 \pm 0.2$ & $4.82 \pm 0.00$ & $3.49 \pm 0.05$ & $56.0 \pm 0.0$ & $3.82 \pm 0.07$ & $3.12 \pm 0.08$ \\
Per-unit dropout & $85.9 \pm 0.3$ & $4.49 \pm 0.00$ & $3.29 \pm 0.05$ & $54.3 \pm 0.2$ & $3.14 \pm 0.08$ & $2.55 \pm 0.08$ \\
Per-unit learning rate & $86.8 \pm 0.2$ & $4.66 \pm 0.01$ & $3.29 \pm 0.10$ & $56.0 \pm 0.3$ & $2.77 \pm 0.14$ & $2.02 \pm 0.14$ \\
Per-unit activation slope & $\mathbf{87.8 \pm 0.1}$ & $4.19 \pm 0.07$ & $2.94 \pm 0.08$ & $56.4 \pm 0.3$ & $2.37 \pm 0.03$ & $1.56 \pm 0.06$ \\
Residual (identity) & $87.7 \pm 0.0$ & $3.44 \pm 0.12$ & $1.83 \pm 0.11$ & $\mathbf{57.2 \pm 0.2}$ & $2.05 \pm 0.04$ & $1.25 \pm 0.02$ \\
\midrule
\wasym{} & $87.1 \pm 0.4$ & $0.55 \pm 0.02$ & $-0.45 \pm 0.09$ & $55.6 \pm 0.4$ & $0.73 \pm 0.07$ & $-0.40 \pm 0.08$ \\
Banded \wasym{} & $86.3 \pm 0.3$ & $1.20 \pm 0.06$ & $-0.01 \pm 0.03$ & $53.3 \pm 0.2$ & $0.83 \pm 0.02$ & $-0.15 \pm 0.05$ \\
\wasym{} + act.\ slope & $87.2 \pm 0.0$ & $0.39 \pm 0.02$ & $-0.64 \pm 0.02$ & $55.4 \pm 0.6$ & $0.43 \pm 0.02$ & $-0.56 \pm 0.06$ \\
\wasym{} + res.\ (diag.) + act. & $87.3 \pm 0.1$ & $\mathbf{0.34 \pm 0.01}$ & $-0.53 \pm 0.03$ & $55.0 \pm 0.2$ & $\mathbf{0.36 \pm 0.03}$ & $-0.52 \pm 0.05$ \\
\bottomrule
\end{tabular}
}
\end{table}

\subsubsection*{Multi-round FedAvg}
\begin{figure}[ht!]
  \centering
  \includegraphics[width=\linewidth]{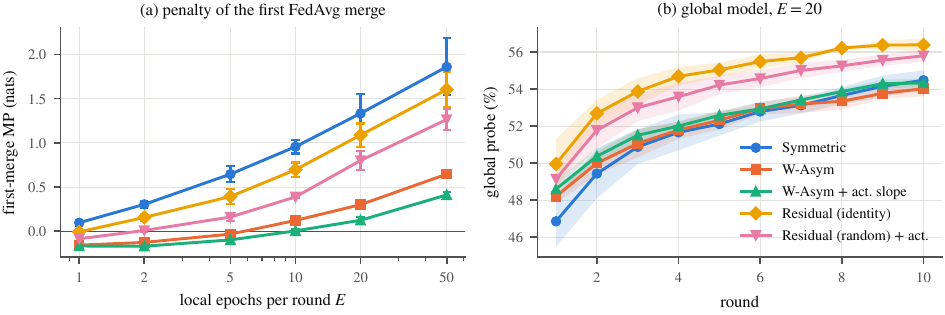}
  \caption{FedAvg on CIFAR-10, 10 clients, Dirichlet $\alpha=0.1$, mean and $\pm$ std. (left)
  Merge penalty of the first aggregation versus local epochs per round; negative values mean the average is better
  than the clients. (right) Linear probe of the global model per round, $E=20$.}
  \label{fig:fedsym_comm}
\end{figure}

The one-shot result did not carry over to multi-round training (\cref{tab:fedsym_comm,fig:fedsym_comm}). The
penalty of the first FedAvg merge grows with the number of local epochs $E$ for every variant, and the shared prior
keeps it small (CIFAR-10, $\alpha = 0.1$, $E = 20$: 0.13 nats with \wasym{} and activation slopes against 1.33 for
the symmetric MLP). From the second or third round on, however, the penalty is negative for every model: once the
clients have been averaged, they stay in one basin however long they train locally. The head start therefore
matters only when training is short. With one local epoch per round, the asymmetric priors lead after 10 rounds
(CIFAR-10: 47--48\% against 44--45\%), but at $E \geq 20$ the symmetric MLP matches or beats \wasym{} ($-0.3$ to
$+0.8$ points). The best model in every CIFAR-10 cell is not an asymmetric one but the residual MLP with an identity
skip (57.7\% and 58.5\% at $E = 50$, against 56.0\% and 56.7\% for the symmetric MLP), an architectural effect
unrelated to symmetry.

\begin{table}[ht!]
  \centering
  \caption{FedAvg with 10 clients: linear probe (\%) of the global model after 10 rounds of $E$ local epochs; shared
  initialisation; mean $\pm$ std.}
  \label{tab:fedsym_comm}
  \small
  \resizebox{\linewidth}{!}{% Generated by scripts/figures_fedsym.py from data/; do not edit by hand.
\begin{tabular}{@{}lcccccc@{}}
\toprule
 & \multicolumn{3}{c}{IID ($\alpha=0$)} & \multicolumn{3}{c}{Dirichlet $\alpha=0.1$} \\
\cmidrule(lr){2-4}\cmidrule(lr){5-7} Variant & $E=1$ & $E=20$ & $E=50$ & $E=1$ & $E=20$ & $E=50$ \\
\midrule
\multicolumn{7}{@{}l}{\textit{F-MNIST}} \\
Symmetric & $85.1 \pm 0.4$ & $86.2 \pm 0.3$ & $86.7 \pm 0.2$ & $84.8 \pm 0.4$ & $85.9 \pm 0.2$ & $86.4 \pm 0.4$ \\
\wasym{} & $85.5 \pm 0.1$ & $86.6 \pm 0.0$ & $87.0 \pm 0.2$ & $85.6 \pm 0.1$ & $86.6 \pm 0.2$ & $87.0 \pm 0.1$ \\
\wasym{} + act.\ slope & $85.8 \pm 0.1$ & $87.1 \pm 0.1$ & $87.4 \pm 0.1$ & $85.9 \pm 0.2$ & $87.1 \pm 0.2$ & $87.2 \pm 0.3$ \\
Residual (identity) & $86.4 \pm 0.1$ & $87.3 \pm 0.1$ & $87.5 \pm 0.3$ & $86.3 \pm 0.1$ & $87.2 \pm 0.1$ & $87.6 \pm 0.2$ \\
Residual (random) + act.\ slope & $\mathbf{86.5 \pm 0.1}$ & $\mathbf{87.6 \pm 0.1}$ & $\mathbf{87.8 \pm 0.3}$ & $\mathbf{86.6 \pm 0.1}$ & $\mathbf{87.4 \pm 0.1}$ & $\mathbf{87.8 \pm 0.1}$ \\
\multicolumn{7}{@{}l}{\textit{CIFAR-10}} \\
Symmetric & $44.2 \pm 0.3$ & $53.4 \pm 0.4$ & $56.0 \pm 0.4$ & $45.1 \pm 1.1$ & $54.5 \pm 0.5$ & $56.7 \pm 0.4$ \\
\wasym{} & $47.1 \pm 0.4$ & $53.7 \pm 0.2$ & $55.6 \pm 0.1$ & $47.4 \pm 0.6$ & $54.0 \pm 0.4$ & $55.9 \pm 0.4$ \\
\wasym{} + act.\ slope & $47.7 \pm 0.4$ & $53.6 \pm 0.2$ & $55.7 \pm 0.4$ & $48.3 \pm 0.3$ & $54.3 \pm 0.3$ & $56.1 \pm 0.2$ \\
Residual (identity) & $\mathbf{48.2 \pm 0.2}$ & $\mathbf{55.7 \pm 0.2}$ & $\mathbf{57.7 \pm 0.1}$ & $\mathbf{49.1 \pm 0.8}$ & $\mathbf{56.4 \pm 0.3}$ & $\mathbf{58.5 \pm 0.4}$ \\
Residual (random) + act.\ slope & $46.3 \pm 0.2$ & $55.6 \pm 0.2$ & $56.9 \pm 0.5$ & $47.5 \pm 0.8$ & $55.8 \pm 0.3$ & $57.6 \pm 0.5$ \\
\bottomrule
\end{tabular}
}
\end{table}

\subsubsection*{Alignment-based aggregation and permutation locality}
If the prior does not remove the symmetry completely, the remaining permutations might at least be \emph{local}:
units would swap only with units whose prior is similar, and alignment could be restricted to a few candidates.
\Cref{tab:fedsym_locality} shows that this holds only for a graded prior. With random \wasym{} 97--99\% of the units
stay in place, and the symmetry gap is at most 0.01 nats, so there is little left to align, and the few units that do
move land among their 8 prior-nearest units only 1.7--4.7\% of the time (chance: 1.6\%). With the banded prior,
64--80\% of the moved units land there. Aggregation that aligns the clients first (\cref{tab:fedsym_agg}) adds little
on top of \wasym{} ($-0.2$ to $+0.5$ points), and it is no substitute for the prior: for the symmetric MLP it helps only the
first CIFAR-10 merge at $E = 50$ (45.4 to 48.1\% IID, 47.8 to 49.7\% non-IID), a gain that is gone by round 10, and
it lowers the probe on Fashion-MNIST.

\begin{table}[ht!]
  \centering
  \caption{Which hidden units move between clients, relative to the shared prior: CIFAR-10, FedAvg with 10 clients,
  Dirichlet $\alpha=0.1$, shared initialisation, 2 rounds of 20 local epochs; mean $\pm$ std.
  Unmoved: units matched to themselves by the alignment. Locality ratio: prior distance of moved units to their
  match over the mean prior distance to all units (1: random; 0: only swaps of prior-identical units). Within 8:
  moved units matched within their 8 prior-nearest units (chance 1.6\%). $\SG$ full / local-8: symmetry gap (nats)
  with unrestricted alignment and with alignment restricted to the 8 prior-nearest units. Variants without \wasym{}
  have no prior of their own; the \wasym{} prior is used as a null reference.}
  \label{tab:fedsym_locality}
  \small
  \resizebox{\linewidth}{!}{% Generated by scripts/figures_fedsym.py from data/; do not edit by hand.
\begin{tabular}{@{}lccccc@{}}
\toprule
Variant & Unmoved (\%) & Locality ratio & Within 8 (\%) & $\SG$ full & $\SG$ local-8 \\
\midrule
Symmetric & $63.9 \pm 16.8$ & $1.00 \pm 0.00$ & $1.2 \pm 0.0$ & $-0.105 \pm 0.126$ & $-0.002 \pm 0.003$ \\
Per-unit dropout & $57.1 \pm 21.6$ & $0.75 \pm 0.04$ & $2.2 \pm 0.3$ & $-0.127 \pm 0.129$ & $-0.020 \pm 0.023$ \\
Per-unit learning rate & $71.4 \pm 17.4$ & $0.83 \pm 0.04$ & $1.5 \pm 0.3$ & $-0.088 \pm 0.109$ & $-0.011 \pm 0.011$ \\
Per-unit activation slope & $81.6 \pm 12.5$ & $0.71 \pm 0.02$ & $1.7 \pm 0.4$ & $-0.103 \pm 0.113$ & $-0.003 \pm 0.004$ \\
Residual (diagonal) & $79.9 \pm 10.7$ & $0.69 \pm 0.05$ & $14.7 \pm 0.9$ & $-0.074 \pm 0.077$ & $-0.024 \pm 0.026$ \\
\wasym{} & $97.0 \pm 1.8$ & $0.98 \pm 0.00$ & $2.6 \pm 2.5$ & $-0.008 \pm 0.006$ & $0.000 \pm 0.000$ \\
\wasym{} + act.\ slope & $99.4 \pm 0.8$ & $0.76 \pm 0.07$ & $1.7 \pm 2.3$ & $-0.001 \pm 0.001$ & $0.000 \pm 0.000$ \\
\wasym{} + residual (diag.) & $97.6 \pm 1.6$ & $0.92 \pm 0.04$ & $4.7 \pm 2.0$ & $-0.007 \pm 0.004$ & $0.000 \pm 0.000$ \\
Banded \wasym{} & $89.2 \pm 5.8$ & $0.22 \pm 0.03$ & $63.8 \pm 4.0$ & $-0.015 \pm 0.012$ & $0.001 \pm 0.002$ \\
Banded \wasym{} + act.\ slope & $93.0 \pm 3.4$ & $0.06 \pm 0.02$ & $79.8 \pm 8.3$ & $-0.014 \pm 0.008$ & $-0.001 \pm 0.000$ \\
\bottomrule
\end{tabular}
}
\end{table}

\begin{table}[ht!]
  \centering
  \caption{Naive FedAvg versus alignment-based aggregation: linear probe (\%) of the global model after the first
  and the tenth round; 10 clients, mean $\pm$ std. Aligned: Hungarian matching of the hidden units
  of every client to the largest client before averaging (symmetric MLP); for \wasym{}, matching restricted to the
  8 prior-nearest units.}
  \label{tab:fedsym_agg}
  \small
  \resizebox{\linewidth}{!}{% Generated by scripts/figures_fedsym.py from data/; do not edit by hand.
\begin{tabular}{@{}lcccccccc@{}}
\toprule
 & \multicolumn{4}{c}{$E=20$} & \multicolumn{4}{c}{$E=50$} \\
\cmidrule(lr){2-5}\cmidrule(lr){6-9} & \multicolumn{2}{c}{Round 1} & \multicolumn{2}{c}{Round 10} & \multicolumn{2}{c}{Round 1} & \multicolumn{2}{c}{Round 10} \\
\cmidrule(lr){2-3}\cmidrule(lr){4-5}\cmidrule(lr){6-7}\cmidrule(lr){8-9} Variant & Naive & Aligned & Naive & Aligned & Naive & Aligned & Naive & Aligned \\
\midrule
\multicolumn{9}{@{}l}{\textit{F-MNIST}, IID} \\
Symmetric & $84.5 \pm 0.1$ & $82.7 \pm 0.1$ & $86.2 \pm 0.3$ & $85.8 \pm 0.2$ & $84.2 \pm 0.4$ & $83.2 \pm 0.1$ & $86.7 \pm 0.2$ & $86.4 \pm 0.4$ \\
\wasym{} & $\mathbf{85.6 \pm 0.2}$ & $\mathbf{85.6 \pm 0.2}$ & $\mathbf{86.6 \pm 0.0}$ & $\mathbf{86.8 \pm 0.2}$ & $\mathbf{86.2 \pm 0.0}$ & $\mathbf{86.2 \pm 0.1}$ & $\mathbf{87.0 \pm 0.2}$ & $\mathbf{87.2 \pm 0.2}$ \\
Banded \wasym{} & $82.2 \pm 0.3$ & $81.8 \pm 0.1$ & $85.2 \pm 0.2$ & $85.1 \pm 0.1$ & $83.1 \pm 0.0$ & $83.0 \pm 0.1$ & $86.1 \pm 0.2$ & $86.0 \pm 0.2$ \\
\multicolumn{9}{@{}l}{\textit{F-MNIST}, Dirichlet $\alpha=0.1$} \\
Symmetric & $84.1 \pm 0.5$ & $82.3 \pm 0.3$ & $85.9 \pm 0.2$ & $84.8 \pm 0.6$ & $83.9 \pm 0.2$ & $82.7 \pm 0.1$ & $86.4 \pm 0.4$ & $85.8 \pm 0.4$ \\
\wasym{} & $\mathbf{85.4 \pm 0.2}$ & $\mathbf{85.4 \pm 0.2}$ & $\mathbf{86.6 \pm 0.2}$ & $\mathbf{86.6 \pm 0.2}$ & $\mathbf{85.8 \pm 0.1}$ & $\mathbf{85.8 \pm 0.2}$ & $\mathbf{87.0 \pm 0.1}$ & $\mathbf{86.9 \pm 0.0}$ \\
Banded \wasym{} & $81.1 \pm 0.3$ & $81.1 \pm 0.6$ & $85.3 \pm 0.1$ & $85.1 \pm 0.2$ & $82.1 \pm 0.1$ & $81.8 \pm 0.5$ & $86.2 \pm 0.1$ & $86.2 \pm 0.1$ \\
\multicolumn{9}{@{}l}{\textit{CIFAR-10}, IID} \\
Symmetric & $45.3 \pm 0.2$ & $44.9 \pm 0.4$ & $53.4 \pm 0.4$ & $52.2 \pm 0.1$ & $45.4 \pm 0.4$ & $48.1 \pm 0.3$ & $\mathbf{56.0 \pm 0.4}$ & $\mathbf{55.9 \pm 0.5}$ \\
\wasym{} & $\mathbf{47.7 \pm 0.2}$ & $\mathbf{47.7 \pm 0.4}$ & $\mathbf{53.7 \pm 0.2}$ & $\mathbf{53.8 \pm 0.2}$ & $\mathbf{48.6 \pm 0.2}$ & $\mathbf{48.7 \pm 0.4}$ & $55.6 \pm 0.1$ & $55.4 \pm 0.6$ \\
Banded \wasym{} & $42.2 \pm 0.2$ & $42.2 \pm 0.1$ & $50.5 \pm 0.3$ & $50.5 \pm 0.4$ & $44.1 \pm 0.1$ & $44.2 \pm 0.1$ & $53.5 \pm 0.3$ & $53.5 \pm 0.3$ \\
\multicolumn{9}{@{}l}{\textit{CIFAR-10}, Dirichlet $\alpha=0.1$} \\
Symmetric & $46.9 \pm 1.4$ & $46.9 \pm 0.7$ & $\mathbf{54.5 \pm 0.5}$ & $53.7 \pm 0.5$ & $47.8 \pm 2.0$ & $\mathbf{49.7 \pm 0.7}$ & $\mathbf{56.7 \pm 0.4}$ & $\mathbf{56.7 \pm 0.5}$ \\
\wasym{} & $\mathbf{48.2 \pm 0.4}$ & $\mathbf{48.3 \pm 0.3}$ & $54.0 \pm 0.4$ & $\mathbf{54.3 \pm 0.1}$ & $\mathbf{49.0 \pm 0.7}$ & $49.0 \pm 0.7$ & $55.9 \pm 0.4$ & $56.4 \pm 0.3$ \\
Banded \wasym{} & $43.1 \pm 0.7$ & $42.9 \pm 0.6$ & $51.5 \pm 0.6$ & $51.5 \pm 0.9$ & $44.7 \pm 0.6$ & $44.9 \pm 0.7$ & $54.6 \pm 0.2$ & $54.6 \pm 0.3$ \\
\bottomrule
\end{tabular}
}
\end{table}

\subsubsection*{Serverless gossip}
\begin{figure}[ht!]
  \centering
  \includegraphics[width=\linewidth]{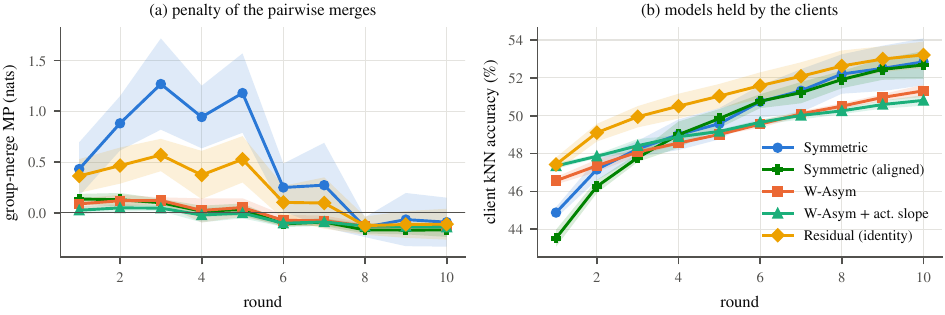}
  \caption{Serverless gossip on CIFAR-10, setting of \cref{tab:fedsym_gossip}; mean and $\pm$ std.
  (left) Penalty of the pairwise merges per round. (right) $k$-NN accuracy of the client models per round (the linear probe
  is only computed after the last round).}
  \label{fig:fedsym_gossip}
\end{figure}

FedAvg re-synchronises all clients every round, which hides the symmetry after the first merge. Without a server,
clients merge only in pairs, consensus forms slowly, and many merges happen between models that drifted apart from
different initialisations. If the prior helps anywhere, it should help there. Before running this experiment, we
fixed the decision rule: a major gain requires the client probe of \wasym{} to beat both the symmetric and the
residual MLP by clearly more than the noise (about 2 points on CIFAR-10) on both datasets, a gain that persists
over rounds, and plain merging with the prior to match aligned merging without it. \Cref{tab:fedsym_gossip} shows that
the prior again fixes the merge: the first pairwise penalty drops from 0.43 to 0.09 nats on CIFAR-10 and from 1.09 to
0.13 on Fashion-MNIST. The final client probe on CIFAR-10, however, is within noise of the symmetric MLP (53.7\%
and 53.9\% against 53.5\%), aligned merging of symmetric models is as good (54.0\%), and the residual MLP is best or
tied (56.2\% and 86.8\%). The penalty of the symmetric MLP stays high for five rounds (\cref{fig:fedsym_gossip}),
longer than in FedAvg, yet the client models catch up: by the last round the per-round $k$-NN accuracy of the
\wasym{} variants is even 1.5--2.0 points below that of the symmetric MLP (51.3\% and 50.8\% against 52.9\%), although
their final linear probes are within noise. By the pre-registered rule, the outcome is no major gain.

\begin{table}[ht!]
  \centering
  \caption{Serverless gossip: 10 clients, Dirichlet $\alpha=0.1$, independent initialisations, 10 rounds of 20 local
  epochs; after each round, random disjoint pairs of clients average their models; mean $\pm$ std.
  $\MP$ round 1: penalty of the first pairwise merges (nats). Consensus: mean relative distance between the client
  models after the last round. Client probe: linear probe (\%) of the models the clients hold, averaged over clients.
  Aligned merges: Hungarian matching of the hidden units before each pairwise average.}
  \label{tab:fedsym_gossip}
  \small
  \resizebox{\linewidth}{!}{% Generated by scripts/figures_fedsym.py from data/; do not edit by hand.
\begin{tabular}{@{}lcccccc@{}}
\toprule
 & \multicolumn{3}{c}{F-MNIST} & \multicolumn{3}{c}{CIFAR-10} \\
\cmidrule(lr){2-4}\cmidrule(lr){5-7} Variant & $\MP$ round 1 & Consensus & Client probe & $\MP$ round 1 & Consensus & Client probe \\
\midrule
Symmetric & $1.09 \pm 0.36$ & $0.54 \pm 0.05$ & $85.0 \pm 0.1$ & $0.43 \pm 0.26$ & $0.36 \pm 0.16$ & $53.5 \pm 1.2$ \\
Symmetric (aligned merges) & $0.31 \pm 0.14$ & $1.05 \pm 0.11$ & $85.1 \pm 0.2$ & $0.14 \pm 0.05$ & $0.55 \pm 0.38$ & $54.0 \pm 0.8$ \\
\wasym{} & $0.13 \pm 0.09$ & $0.40 \pm 0.04$ & $86.5 \pm 0.2$ & $0.09 \pm 0.05$ & $0.28 \pm 0.09$ & $53.7 \pm 0.3$ \\
\wasym{} + act.\ slope & $\mathbf{0.09 \pm 0.07}$ & $0.36 \pm 0.04$ & $86.7 \pm 0.1$ & $\mathbf{0.03 \pm 0.04}$ & $0.25 \pm 0.07$ & $53.9 \pm 0.7$ \\
Residual (identity) & $0.79 \pm 0.26$ & $0.54 \pm 0.05$ & $\mathbf{86.8 \pm 0.2}$ & $0.36 \pm 0.17$ & $0.35 \pm 0.18$ & $\mathbf{56.2 \pm 0.7}$ \\
\bottomrule
\end{tabular}
}
\end{table}

\paragraph{Analysis.}
The parameter symmetries of contrastive MLPs are real and large, and a shared asymmetric prior is a cheap and
effective way to remove them: it needs no change to the aggregation at almost no loss in accuracy. But the damage they
cause is confined to merges between models that have not yet shared a starting point. One synchronisation, whether a
FedAvg round or a few gossip exchanges, puts the clients into a common basin, after which the symmetric model trains
as well as the asymmetric one, and a residual connection matters more than either. The closest prior work, TNA-PFN
\citep{li2024training}, also fixes part of the weights during training to reduce permutation symmetry, and reports
better linear mode connectivity and model fusion, including in federated learning. Our results add the negative
half: in multi-round and
serverless federated contrastive learning, the first-merge advantage does not translate into a better final model.

\begin{takeaway}
\textbf{Takeaway}: A shared asymmetric prior makes independently trained contrastive models mergeable, but the symmetry it removes matters only
at the first merge, so it does not improve multi-round or serverless federated training.
\end{takeaway}

\section{Lessons Learned and Future Directions}
\label{sec:lessons}

Read together, the negative results are less a list of unrelated failures than two mechanisms seen from several
sides.

\subsection{What the negative results have in common}

\paragraph{Local objectives that do not change with depth produce redundancy.}
Whenever every block or step received the same local task, depth stopped improving the result after the first few blocks: the
greedy ViT saturated after three or four blocks, the recurrent \grim{} encoders improved only at their first step, and
in the spatial recurrent ResNet the gradients of consecutive steps had a cosine above 0.97 beyond the second step, so
later steps were asked for the same change as earlier ones. Removing interference (EMA targets, PCGrad) did not help,
because there was no interference to remove; the steps did not disagree, and they were redundant. The one line in which
depth kept improving the result is the one whose local task changed along the network: in \itmf{} the label noise decreases from
block to block, and on CIFAR the accuracy rose with almost every block. This is a single, small-scale observation, but
it points to the main requirement for local learning: every block needs a task that the previous block has not
already solved.

\paragraph{Results on small models and easy data did not transfer.}
\itmf{}'s advantage was shown on MLPs only, and the greedy ViT on ImageNet-100 was the first test at scale; \fedsym{}'s
large gains in one-shot merging disappeared in multi-round training. In each case, the small setting was the one in
which the mechanism was easiest to see, and the larger setting removed the conditions that made it matter.

\paragraph{Simple baselines beat the proposed mechanisms.}
End-to-end training of the same ViT, a loss at the last step instead of every step, a non-recurrent network of the
same depth, and an identity residual connection in the \fedsym{} MLP each did better than the mechanism we were
testing. Such baselines are worth running first, since they redirect a line early.

\paragraph{Symmetries are real, but matter only at the first merge.}
The parameter symmetries of contrastive MLPs explain 71--82\% of the loss when independently initialised models are
averaged once, and a shared asymmetric prior removes most of it. But one synchronisation repairs the damage, after
which symmetric and asymmetric models train equally well, and inside a single recurrent model symmetry breaking did
not affect depth at all. Symmetry turned out to be a property worth measuring, not a bottleneck worth removing.

\subsection{Future directions}

\begin{itemize}[leftmargin=*]
  \item \textbf{Local targets that change with depth.} The \itmf{} observation suggests making every block's task
  different from the previous one: decreasing label noise, information budgets that tighten along the network,
  prediction of the next block's representation rather than of the label, or an explicit penalty on the similarity
  between consecutive blocks' representations. The step-gradient cosine is a cheap test of whether a design succeeds.
  \item \textbf{Short-range credit assignment.} Between fully greedy and end-to-end training, back-propagating over
  windows of two or three blocks keeps most of the memory savings and may be enough to let blocks specialise.
  \item \textbf{\fedsym{} where merges stay hard.} The prior helps exactly where models have not shared a starting
  point: one-shot federated learning, clients that join with their own initialisation, and asynchronous or
  serverless merging of stale models. Testing these settings, with convolutional \wasym{} layers, a supervised control
  and an identity-residual backbone by default, is the natural continuation.
\end{itemize}

\section{Conclusion}
\label{sec:conclusion}

We set out to train neural networks without end-to-end back-propagation and followed this question through local objectives for MLPs (\itmf{}), greedy vision transformers (\infovit{}), diffusion over label embeddings (\dcsm{}), greedy recurrent encoders (\grim{} and \srr{}), and symmetry breaking for federated contrastive learning (\fedsym{}). While these attempts have not yet yielded a scalable replacement for end-to-end back-propagation, their mixed and negative outcomes are not independent and point to two clear structural mechanisms. First, local objectives that remain identical along the network leave later blocks with little new to learn. The only setting in which depth kept improving accuracy (\itmf{}) was also the one whose local task evolved from block to block. Second, the parameter symmetries of contrastive networks are real and can be removed cheaply through a shared asymmetric prior, yet they primarily affect regimes in which models that have never been synchronised are averaged.

Taken together, these findings narrow the design space rather than closing the problem, leaving ample room for progress. Designing local objectives that change with depth, or pairing them with short-range credit assignment across small windows of blocks, remains a promising direction towards retaining the memory and parallelism benefits of local learning without collapsing into redundancy. Likewise, training-time symmetry breaking warrants further exploration in settings where merges stay hard, including one-shot, asynchronous, and decentralised learning with richer architectures. We hope this systematic account of both working mechanisms and failure modes serves as a useful starting point for future research along these directions.

\bibliographystyle{unsrtnat}
\bibliography{references}

@article{hinton2022forward,
	title        = {{The Forward-Forward Algorithm: Some Preliminary Investigations}},
	author       = {Hinton, Geoffrey},
	year         = 2022,
	journal      = {arXiv preprint arXiv:2212.13345}
}

@article{gong2025monoforward,
	title        = {{Mono-Forward: Backpropagation-Free Algorithm for Efficient Neural Network Training Harnessing Local Errors}},
	author       = {Gong, James and Li, Bruce and Abdulla, Waleed},
	year         = 2025,
	journal      = {arXiv preprint arXiv:2501.09238v1}
}

@article{lillicrap2016random,
	title        = {{Random synaptic feedback weights support error backpropagation for deep learning}},
	author       = {Lillicrap, Timothy P. and Cownden, Daniel and Tweed, Douglas B. and Akerman, Colin J.},
	year         = 2016,
	journal      = {Nature Communications},
	volume       = 7,
	pages        = 13276
}

@inproceedings{nokland2016direct,
	title        = {{Direct Feedback Alignment Provides Learning in Deep Neural Networks}},
	author       = {N{\o}kland, Arild},
	year         = 2016,
	booktitle    = {Advances in Neural Information Processing Systems}
}

@inproceedings{nokland2019training,
	title        = {{Training Neural Networks with Local Error Signals}},
	author       = {N{\o}kland, Arild and Eidnes, Lars Hiller},
	year         = 2019,
	booktitle    = {International Conference on Machine Learning}
}

@inproceedings{belilovsky2019greedy,
	title        = {{Greedy Layerwise Learning Can Scale to {ImageNet}}},
	author       = {Belilovsky, Eugene and Eickenberg, Michael and Oyallon, Edouard},
	year         = 2019,
	booktitle    = {International Conference on Machine Learning}
}

@inproceedings{belilovsky2020decoupled,
	title        = {{Decoupled Greedy Learning of {CNNs}}},
	author       = {Belilovsky, Eugene and Eickenberg, Michael and Oyallon, Edouard},
	year         = 2020,
	booktitle    = {International Conference on Machine Learning}
}

@inproceedings{lowe2019putting,
	title        = {{Putting An End to End-to-End: Gradient-Isolated Learning of Representations}},
	author       = {L{\"o}we, Sindy and O'Connor, Peter and Veeling, Bastiaan S.},
	year         = 2019,
	booktitle    = {Advances in Neural Information Processing Systems}
}

@inproceedings{wang2021revisiting,
	title        = {{Revisiting Locally Supervised Learning: an Alternative to End-to-end Training}},
	author       = {Wang, Yulin and Ni, Zanlin and Song, Shiji and Yang, Le and Huang, Gao},
	year         = 2021,
	booktitle    = {International Conference on Learning Representations}
}

@inproceedings{xiong2020loco,
	title        = {{{LoCo}: Local Contrastive Representation Learning}},
	author       = {Xiong, Yuwen and Ren, Mengye and Urtasun, Raquel},
	year         = 2020,
	booktitle    = {Advances in Neural Information Processing Systems}
}

@inproceedings{lorberbom2024layer,
	title        = {{Layer Collaboration in the Forward-Forward Algorithm}},
	author       = {Lorberbom, Guy and Gat, Itai and Adi, Yossi and Schwing, Alexander and Hazan, Tamir},
	year         = 2024,
	booktitle    = {AAAI Conference on Artificial Intelligence}
}

@article{tishby2000information,
	title        = {{The information bottleneck method}},
	author       = {Tishby, Naftali and Pereira, Fernando C. and Bialek, William},
	year         = 2000,
	journal      = {arXiv preprint physics/0004057}
}

@article{sakamoto2024endtoend,
	title        = {{End-to-End Training Induces Information Bottleneck through Layer-Role Differentiation: A Comparative Analysis with Layer-wise Training}},
	author       = {Sakamoto, Keitaro and Sato, Issei},
	year         = 2024,
	journal      = {Transactions on Machine Learning Research}
}

@inproceedings{dosovitskiy2021image,
	title        = {{An Image is Worth 16x16 Words: Transformers for Image Recognition at Scale}},
	author       = {Dosovitskiy, Alexey and Beyer, Lucas and Kolesnikov, Alexander and Weissenborn, Dirk and Zhai, Xiaohua and Unterthiner, Thomas and Dehghani, Mostafa and Minderer, Matthias and Heigold, Georg and Gelly, Sylvain and Uszkoreit, Jakob and Houlsby, Neil},
	year         = 2021,
	booktitle    = {International Conference on Learning Representations}
}

@inproceedings{he2016deep,
	title        = {{Deep Residual Learning for Image Recognition}},
	author       = {He, Kaiming and Zhang, Xiangyu and Ren, Shaoqing and Sun, Jian},
	year         = 2016,
	booktitle    = {IEEE Conference on Computer Vision and Pattern Recognition}
}

@inproceedings{dehghani2019universal,
	title        = {{Universal Transformers}},
	author       = {Dehghani, Mostafa and Gouws, Stephan and Vinyals, Oriol and Uszkoreit, Jakob and Kaiser, {\L}ukasz},
	year         = 2019,
	booktitle    = {International Conference on Learning Representations}
}

@inproceedings{bai2019deep,
	title        = {{Deep Equilibrium Models}},
	author       = {Bai, Shaojie and Kolter, J. Zico and Koltun, Vladlen},
	year         = 2019,
	booktitle    = {Advances in Neural Information Processing Systems}
}

@inproceedings{schwarzschild2021can,
	title        = {{Can You Learn an Algorithm? Generalizing from Easy to Hard Problems with Recurrent Networks}},
	author       = {Schwarzschild, Avi and Borgnia, Eitan and Gupta, Arjun and Huang, Furong and Vishkin, Uzi and Goldblum, Micah and Goldstein, Tom},
	year         = 2021,
	booktitle    = {Advances in Neural Information Processing Systems}
}

@inproceedings{peebles2023scalable,
	title        = {{Scalable Diffusion Models with Transformers}},
	author       = {Peebles, William and Xie, Saining},
	year         = 2023,
	booktitle    = {IEEE/CVF International Conference on Computer Vision}
}

@inproceedings{vaswani2017attention,
	title        = {{Attention Is All You Need}},
	author       = {Vaswani, Ashish and Shazeer, Noam and Parmar, Niki and Uszkoreit, Jakob and Jones, Llion and Gomez, Aidan N. and Kaiser, {\L}ukasz and Polosukhin, Illia},
	year         = 2017,
	booktitle    = {Advances in Neural Information Processing Systems}
}

@inproceedings{touvron2021training,
	title        = {{Training Data-Efficient Image Transformers \& Distillation through Attention}},
	author       = {Touvron, Hugo and Cord, Matthieu and Douze, Matthijs and Massa, Francisco and Sablayrolles, Alexandre and J{\'e}gou, Herv{\'e}},
	year         = 2021,
	booktitle    = {International Conference on Machine Learning}
}

@article{liao2016bridging,
	title        = {{Bridging the Gaps Between Residual Learning, Recurrent Neural Networks and Visual Cortex}},
	author       = {Liao, Qianli and Poggio, Tomaso},
	year         = 2016,
	journal      = {arXiv preprint arXiv:1604.03640}
}

@inproceedings{ho2020denoising,
	title        = {{Denoising Diffusion Probabilistic Models}},
	author       = {Ho, Jonathan and Jain, Ajay and Abbeel, Pieter},
	year         = 2020,
	booktitle    = {Advances in Neural Information Processing Systems}
}

@inproceedings{song2021denoising,
	title        = {{Denoising Diffusion Implicit Models}},
	author       = {Song, Jiaming and Meng, Chenlin and Ermon, Stefano},
	year         = 2021,
	booktitle    = {International Conference on Learning Representations}
}

@inproceedings{han2022card,
	title        = {{{CARD}: Classification and Regression Diffusion Models}},
	author       = {Han, Xizewen and Zheng, Huangjie and Zhou, Mingyuan},
	year         = 2022,
	booktitle    = {Advances in Neural Information Processing Systems}
}

@inproceedings{mettes2019hyperspherical,
	title        = {{Hyperspherical Prototype Networks}},
	author       = {Mettes, Pascal and van der Pol, Elise and Snoek, Cees G. M.},
	year         = 2019,
	booktitle    = {Advances in Neural Information Processing Systems}
}

@article{oord2018representation,
	title        = {{Representation Learning with Contrastive Predictive Coding}},
	author       = {van den Oord, Aaron and Li, Yazhe and Vinyals, Oriol},
	year         = 2018,
	journal      = {arXiv preprint arXiv:1807.03748}
}

@inproceedings{chen2020simple,
	title        = {{A Simple Framework for Contrastive Learning of Visual Representations}},
	author       = {Chen, Ting and Kornblith, Simon and Norouzi, Mohammad and Hinton, Geoffrey},
	year         = 2020,
	booktitle    = {International Conference on Machine Learning}
}

@inproceedings{wang2020understanding,
	title        = {{Understanding Contrastive Representation Learning through Alignment and Uniformity on the Hypersphere}},
	author       = {Wang, Tongzhou and Isola, Phillip},
	year         = 2020,
	booktitle    = {International Conference on Machine Learning}
}

@inproceedings{khosla2020supervised,
	title        = {{Supervised Contrastive Learning}},
	author       = {Khosla, Prannay and Teterwak, Piotr and Wang, Chen and Sarna, Aaron and Tian, Yonglong and Isola, Phillip and Maschinot, Aaron and Liu, Ce and Krishnan, Dilip},
	year         = 2020,
	booktitle    = {Advances in Neural Information Processing Systems}
}

@inproceedings{tian2020contrastive,
	title        = {{Contrastive Multiview Coding}},
	author       = {Tian, Yonglong and Krishnan, Dilip and Isola, Phillip},
	year         = 2020,
	booktitle    = {European Conference on Computer Vision}
}

@inproceedings{grill2020bootstrap,
	title        = {{Bootstrap Your Own Latent: A New Approach to Self-Supervised Learning}},
	author       = {Grill, Jean-Bastien and Strub, Florian and Altch{\'e}, Florent and Tallec, Corentin and Richemond, Pierre H. and Buchatskaya, Elena and Doersch, Carl and Pires, Bernardo Avila and Guo, Zhaohan Daniel and Azar, Mohammad Gheshlaghi and Piot, Bilal and Kavukcuoglu, Koray and Munos, R{\'e}mi and Valko, Michal},
	year         = 2020,
	booktitle    = {Advances in Neural Information Processing Systems}
}

@inproceedings{rippel2014learning,
	title        = {{Learning Ordered Representations with Nested Dropout}},
	author       = {Rippel, Oren and Gelbart, Michael and Adams, Ryan},
	year         = 2014,
	booktitle    = {International Conference on Machine Learning}
}

@inproceedings{kusupati2022matryoshka,
	title        = {{Matryoshka Representation Learning}},
	author       = {Kusupati, Aditya and Bhatt, Gantavya and Rege, Aniket and Wallingford, Matthew and Sinha, Aditya and Ramanujan, Vivek and Howard-Snyder, William and Chen, Kaifeng and Kakade, Sham and Jain, Prateek and Farhadi, Ali},
	year         = 2022,
	booktitle    = {Advances in Neural Information Processing Systems}
}

@inproceedings{yu2020gradient,
	title        = {{Gradient Surgery for Multi-Task Learning}},
	author       = {Yu, Tianhe and Kumar, Saurabh and Gupta, Abhishek and Levine, Sergey and Hausman, Karol and Finn, Chelsea},
	year         = 2020,
	booktitle    = {Advances in Neural Information Processing Systems}
}

@inproceedings{mcmahan2017communication,
	title        = {{Communication-Efficient Learning of Deep Networks from Decentralized Data}},
	author       = {McMahan, H. Brendan and Moore, Eider and Ramage, Daniel and Hampson, Seth and Ag{\"u}era y Arcas, Blaise},
	year         = 2017,
	booktitle    = {International Conference on Artificial Intelligence and Statistics}
}

@article{hsu2019measuring,
	title        = {{Measuring the Effects of Non-Identical Data Distribution for Federated Visual Classification}},
	author       = {Hsu, Tzu-Ming Harry and Qi, Hang and Brown, Matthew},
	year         = 2019,
	journal      = {arXiv preprint arXiv:1909.06335}
}

@inproceedings{li2020federated,
	title        = {{Federated Optimization in Heterogeneous Networks}},
	author       = {Li, Tian and Sahu, Anit Kumar and Zaheer, Manzil and Sanjabi, Maziar and Talwalkar, Ameet and Smith, Virginia},
	year         = 2020,
	booktitle    = {Proceedings of Machine Learning and Systems}
}

@inproceedings{karimireddy2020scaffold,
	title        = {{{SCAFFOLD}: Stochastic Controlled Averaging for Federated Learning}},
	author       = {Karimireddy, Sai Praneeth and Kale, Satyen and Mohri, Mehryar and Reddi, Sashank and Stich, Sebastian and Suresh, Ananda Theertha},
	year         = 2020,
	booktitle    = {International Conference on Machine Learning}
}

@inproceedings{frankle2020linear,
	title        = {{Linear Mode Connectivity and the Lottery Ticket Hypothesis}},
	author       = {Frankle, Jonathan and Dziugaite, Gintare Karolina and Roy, Daniel M. and Carbin, Michael},
	year         = 2020,
	booktitle    = {International Conference on Machine Learning}
}

@inproceedings{entezari2022role,
	title        = {{The Role of Permutation Invariance in Linear Mode Connectivity of Neural Networks}},
	author       = {Entezari, Rahim and Sedghi, Hanie and Saukh, Olga and Neyshabur, Behnam},
	year         = 2022,
	booktitle    = {International Conference on Learning Representations}
}

@inproceedings{ainsworth2023git,
	title        = {{Git Re-Basin: Merging Models modulo Permutation Symmetries}},
	author       = {Ainsworth, Samuel K. and Hayase, Jonathan and Srinivasa, Siddhartha},
	year         = 2023,
	booktitle    = {International Conference on Learning Representations}
}

@inproceedings{wang2020federated,
	title        = {{Federated Learning with Matched Averaging}},
	author       = {Wang, Hongyi and Yurochkin, Mikhail and Sun, Yuekai and Papailiopoulos, Dimitris and Khazaeni, Yasaman},
	year         = 2020,
	booktitle    = {International Conference on Learning Representations}
}

@inproceedings{lim2024empirical,
	title        = {{The Empirical Impact of Neural Parameter Symmetries, or Lack Thereof}},
	author       = {Lim, Derek and Putterman, Theo Moe and Walters, Robin and Maron, Haggai and Jegelka, Stefanie},
	year         = 2024,
	booktitle    = {Advances in Neural Information Processing Systems}
}

@article{li2024training,
	title        = {{Training-time Neuron Alignment through Permutation Subspace for Improving Linear Mode Connectivity and Model Fusion}},
	author       = {Li, Zexi and Li, Zhiqi and Lin, Jie and Shen, Tao and Lin, Tao and Wu, Chao},
	year         = 2024,
	journal      = {arXiv preprint arXiv:2402.01342v1}
}

@article{zhang2020federated,
	title        = {{Federated Unsupervised Representation Learning}},
	author       = {Zhang, Fengda and Kuang, Kun and You, Zhaoyang and Shen, Tao and Xiao, Jun and Zhang, Yin and Wu, Chao and Zhuang, Yueting and Li, Xiaolin},
	year         = 2020,
	journal      = {arXiv preprint arXiv:2010.08982}
}

@inproceedings{saadati2024dimat,
	title        = {{{DIMAT}: Decentralized Iterative Merging-And-Training for Deep Learning Models}},
	author       = {Saadati, Nastaran and Pham, Minh and Saleem, Nasla and Waite, Joshua R. and Balu, Aditya and Jiang, Zhanhong and Hegde, Chinmay and Sarkar, Soumik},
	year         = 2024,
	booktitle    = {IEEE/CVF Conference on Computer Vision and Pattern Recognition}
}

@inproceedings{zhu2026single,
	title        = {{On the Surprising Effectiveness of a Single Global Merging in Decentralized Learning}},
	author       = {Zhu, Tongtian and Zhang, Tianyu and Wang, Mingze and Zhou, Zhanpeng and Wang, Can},
	year         = 2026,
	booktitle    = {International Conference on Learning Representations}
}

@article{lecun1998gradient,
	title        = {{Gradient-based learning applied to document recognition}},
	author       = {LeCun, Yann and Bottou, L{\'e}on and Bengio, Yoshua and Haffner, Patrick},
	year         = 1998,
	journal      = {Proceedings of the IEEE},
	volume       = 86,
	number       = 11,
	pages        = {2278--2324}
}

@article{xiao2017fashion,
	title        = {{Fashion-{MNIST}: a Novel Image Dataset for Benchmarking Machine Learning Algorithms}},
	author       = {Xiao, Han and Rasul, Kashif and Vollgraf, Roland},
	year         = 2017,
	journal      = {arXiv preprint arXiv:1708.07747}
}

@techreport{krizhevsky2009learning,
	title        = {{Learning Multiple Layers of Features from Tiny Images}},
	author       = {Krizhevsky, Alex},
	year         = 2009,
	institution  = {University of Toronto}
}

@article{le2015tiny,
	title        = {{Tiny {ImageNet} Visual Recognition Challenge}},
	author       = {Le, Ya and Yang, Xuan},
	year         = 2015,
	journal      = {CS 231N}
}

\appendix
\crefalias{section}{appendix}

\section{Hyper-parameters}
\label{app:hparams}

This appendix lists the settings behind every reported result. Values are taken from the configuration files and
training scripts of the original repositories; for \itmf{} they are generated from the rerun records
(\texttt{paper/data/itmf\_rerun.csv}).\footnote{The configuration files, training scripts and result records are
available at \coderepo.}

\paragraph{\itmf{}.}
\Cref{tab:itmf_configs} gives the configuration of every cell of \cref{tab:itmf_mlp}. Both methods use 8 blocks or
layers of width 3072, Adam with cosine annealing over 25 epochs, inputs scaled to $[-1, 1]$ and no augmentation. The
random searches drew the learning rate and the weight decay log-uniformly from $[10^{-4}, 10^{-2}]$ and
$[10^{-6}, 10^{-3}]$, the dropout uniformly from $[0, 0.5]$ and the batch size from $\{128, 256, 512\}$ (\itmf{}: also
1024); for \itmf{} in addition $\alpha_{\max} \sim U[1, 20]$, $\gamma \sim U[0, 10]$, the schedule from
$\{$cosine, quadratic, exponential$\}$, the activation from $\{$ReLU, GELU, SiLU$\}$ and weight tying from
$\{$yes, no$\}$. Validation selection used a fixed split of 5{,}000 training images; the selected configuration was
then retrained on the full training set.

\begin{table}[h]
  \centering
  \caption{Configurations of the \itmf{} rerun (\cref{tab:itmf_mlp}). Selected on: validation split (random search,
  20 trials) or test set (original Optuna search; trial number in brackets). LR: learning rate; WD: weight decay;
  $\gamma$: reconstruction weight; Tied: decoder tied to the encoder.}
  \label{tab:itmf_configs}
  \small
  \resizebox{\linewidth}{!}{% Generated by scripts/figures_itmf.py from data/; do not edit by hand.
\begin{tabular}{@{}llllllllllll@{}}
\toprule
Method & Data & Selected on (trial) & LR & WD & Batch & Dropout & Act. & $\alpha_{\max}$ & Schedule & $\gamma$ & Tied \\
\midrule
\itmf{} & MNIST & val. (5) & $1.7\mathrm{e}{-}3$ & $1\mathrm{e}{-}5$ & 512 & 0.05 & SiLU & 10.1 & exponential & 6.12 & yes \\
\itmf{} & F-MNIST & val. (14) & $8.5\mathrm{e}{-}4$ & $9\mathrm{e}{-}6$ & 256 & 0.07 & GELU & 9.2 & quadratic & 8.18 & yes \\
\itmf{} & CIFAR-10 & test (152) & $6.8\mathrm{e}{-}4$ & $5\mathrm{e}{-}6$ & 512 & 0.05 & GELU & 11.5 & exponential & 6.07 & yes \\
\itmf{} & CIFAR-100 & test (94) & $6.5\mathrm{e}{-}4$ & $4\mathrm{e}{-}5$ & 128 & 0.03 & ReLU & 20.0 & exponential & 0.59 & yes \\
\midrule
BP & MNIST & val. (13) & $2.1\mathrm{e}{-}4$ & $4\mathrm{e}{-}5$ & 128 & 0.14 & ReLU & --- & --- & --- & --- \\
BP & F-MNIST & val. (19) & $6.9\mathrm{e}{-}4$ & $6\mathrm{e}{-}6$ & 512 & 0.10 & ReLU & --- & --- & --- & --- \\
BP & CIFAR-10 & val. (12) & $6.0\mathrm{e}{-}4$ & $1\mathrm{e}{-}5$ & 128 & 0.22 & ReLU & --- & --- & --- & --- \\
BP & CIFAR-100 & val. (6) & $3.1\mathrm{e}{-}4$ & $4\mathrm{e}{-}5$ & 128 & 0.23 & ReLU & --- & --- & --- & --- \\
\bottomrule
\end{tabular}
}
\end{table}

%Greedy ViT and 
\paragraph{\infovit{}.}
ViT with 8 blocks, width 192, 3 attention heads, MLP width 768, patch size 16, image size 224 (ImageNet-100); the
greedy CIFAR-100 model has 6 blocks. Adam with learning rate $10^{-3}$ and weight decay $10^{-5}$ (one optimiser per
block for the local models), batch size 1024, 50 epochs on ImageNet-100 and 10 on CIFAR-100. \infovit{}: reconstruction
weight 1, classification weight 1, no label noise.

\paragraph{\dcsm{}.}
Encoder: ViT with 4 blocks, width 384, 8 heads, MLP ratio 2, patch size 2, image size 32, pre-trained with InfoNCE for
100 epochs and frozen. Denoiser: residual MLP with 6 adaptive-layer-norm blocks of width 384; 1{,}000 diffusion steps.
AdamW, learning rate $3 \cdot 10^{-4}$, batch size 512, 100 epochs, bf16 mixed precision, temperature 0.1; InfoNCE
variant: weight 0.1 on the information term, per-dimension noise schedule with ratio $\rho_{\max} = 10$ between the
last and the first dimension.

\paragraph{\grim{}.}
\emph{Symmetry-breaking ablation:} two MLP encoders per regime, 128-d embedding, SGD with learning rate 0.005, batch
size 1024, 30 epochs, InfoNCE temperature 0.3 with a sign bias of 0.1 in all regimes; linear probes trained for 25
epochs (learning rate 0.005) on at most 8{,}192 samples. \emph{Hypersphere \grim{}:} state dimension 2048, $T = 8$,
4 blocks with MLP ratio 4 and dropout 0.1 in the recurrent encoder, step embedding of dimension 128; adapter
pre-trained for 200 epochs (learning rate $10^{-3}$; the ResNet-50 adapter is trained from scratch, in its variant
for small inputs); 30 epochs per stage, learning rate $5 \cdot 10^{-4}$, batch size 2048 (1024 with the ResNet-50
adapter), temperature 0.1, teacher-forced anchoring at 4 sampled earlier steps with weight 1; decoder trained for 10
epochs. \emph{\srr{}:} 256 channels, stem strides $(2, 2)$, 3 blocks per step, $T = 8$, 1024-d projection with $2
\times 2$ pooling, task step bound $\delta = 0.5$ and state commit $\alpha = 0.5$; AdamW with weight decay $10^{-4}$,
learning rate $10^{-3}$ with 10 warm-up epochs and decay to 0, batch size 512, 100 epochs, temperature 0.1, mixed
precision; EMA momentum 0.996 where used. Variants change only the settings named in \cref{tab:grim_srr}.

\paragraph{\fedsym{}.}
Encoder 784 (or 3072)--512--512, projection head 512--128, Adam with learning rate $10^{-3}$ reset every round, batch
size 256, InfoNCE temperature 0.1, SimCLR augmentations computed on the GPU; linear probes on 4{,}096 training
examples. \wasym{}: 10\% of the entries of every weight row frozen to unit-specific random values of scale 4
(``weak'': scale 1); per-unit dropout rates spread over $[0, 0.2]$ around a mean of 0.1; per-unit learning-rate
multipliers in $[1/4, 4]$; activation slopes in $[0, 0.5]$. The strength sweep varies the \wasym{} scale over
$\{0.5, 1, 2, 4\}$ and fraction over $\{0.1, 0.25, 0.5\}$, the mean dropout rate over $\{0.1, 0.2, 0.3\}$ and the
maximum learning-rate ratio over $\{4, 16, 64\}$.

\end{document}